\documentclass{article}
\usepackage{iclr2027_conference,times}
\usepackage[T1]{fontenc}
\usepackage{amsmath,amssymb,amsthm,booktabs,graphicx,tabularx,multirow,microtype}
\usepackage[table]{xcolor}
\usepackage{float}
\usepackage{enumitem}
\usepackage{needspace}
\usepackage{hyperref,xurl,etoolbox,placeins}
\usepackage[all]{hypcap}
\definecolor{RepriseTeal}{HTML}{00857D}
\definecolor{FigureLink}{HTML}{AD4E34}
\definecolor{TableLink}{HTML}{70558E}
\definecolor{SectionLink}{HTML}{395F8A}
\definecolor{CiteLink}{HTML}{087C83}
\definecolor{RepriseTint}{HTML}{EDF6F4}
\definecolor{TableHeader}{HTML}{F0F3F6}
\hypersetup{colorlinks=true,citecolor=CiteLink,linkcolor=SectionLink,urlcolor=SectionLink,
pdfauthor={Qian Xu, Feng Zhang, Wenhao Li, Yuhao Shen, Jinyang Wu, Yifei Xia, Haofeng Xu, Kun Chen, Jun Zhang, Mengsi Lyu, Zhou You, Ruidi Zhu, Lingxiao Wang, Tiezhu Gao, Yonghua Lin, Zhuo Chen, Xiaoyong Du},pdflang={en-US},pdfdisplaydoctitle=true,
pdftitle={REPRISE: Efficient Long-Context Diffusion Inference via Distillation through Reused KV Caches}}
\newcommand{\figref}[1]{\hyperref[#1]{\textcolor{FigureLink}{Fig.~\ref*{#1}}}}
\newcommand{\tabref}[1]{\hyperref[#1]{\textcolor{TableLink}{Table~\ref*{#1}}}}
\newcommand{\secref}[1]{\hyperref[#1]{\textcolor{SectionLink}{Section~\ref*{#1}}}}
\newcommand{\appref}[1]{\hyperref[#1]{\textcolor{SectionLink}{Appendix~\ref*{#1}}}}
\newcommand{\KL}{\operatorname{KL}}
\newcommand{\sg}{\operatorname{stopgrad}}
\newcommand{\softmax}{\operatorname{softmax}}
\newcommand{\R}{\mathbb{R}}
\newcommand{\scorestd}[2]{\mbox{#1{\footnotesize$\,\pm\,$#2}}}
\newcommand{\best}[1]{\textbf{#1}}
\newtheorem{proposition}{Proposition}
\title{\textsc{Reprise}: Efficient Long-Context\\Diffusion Inference via Distillation\\through Reused KV Caches}
\iclrfinalcopy
\author{\hspace*{-\tabcolsep}\parbox[t]{\dimexpr\textwidth-\tabcolsep\relax}{\raggedright\bfseries
Qian~Xu\textsuperscript{1}\enspace Feng~Zhang\textsuperscript{1}\enspace Wenhao~Li\textsuperscript{1}\enspace Yuhao~Shen\textsuperscript{2}\enspace Jinyang~Wu\textsuperscript{3}\enspace Yifei~Xia\textsuperscript{4}\\[1pt]
Haofeng~Xu\textsuperscript{5}\enspace Kun~Chen\textsuperscript{6}\enspace Jun~Zhang\textsuperscript{2}\enspace Mengsi~Lyu\textsuperscript{7}\enspace Zhou~You\textsuperscript{7}\enspace Ruidi~Zhu\textsuperscript{7}\\[1pt]
Lingxiao~Wang\textsuperscript{7}\enspace Tiezhu~Gao\textsuperscript{7}\enspace Yonghua~Lin\textsuperscript{7}\enspace Zhuo~Chen\textsuperscript{7}\enspace Xiaoyong~Du\textsuperscript{1}\endgraf\vspace{4pt}
\normalfont\small
\textsuperscript{1}Renmin~University~of~China\quad \textsuperscript{2}Zhejiang~University\quad \textsuperscript{3}Tsinghua~University\\
\textsuperscript{4}Peking~University\quad \textsuperscript{5}The~University~of~Hong~Kong\quad \textsuperscript{6}Ant~Group\\
\textsuperscript{7}Beijing~Academy~of~Artificial~Intelligence\endgraf}}

\begin{document}
\maketitle
\lhead{Accepted at ICLR 2027}

\begin{abstract}
\leavevmode Bidirectional diffusion language models repeatedly recompute key--value (KV) states for long prompts during generation, incurring substantial inference cost. Sparse attention and cache reuse reduce this cost; adapting models to these approximate states helps preserve generation quality. We propose \textsc{Reprise}, which distills a frozen dense teacher into a student using sparse attention and reused caches. Selective replay exploits generation refreshes that overwrite historical generation KV, rebuilding only the cache computations required by selected predictions so later losses train prompt-cache construction. Inference combines sparse prompt attention with separate prompt and generation refresh schedules. We evaluate UltraLLaDA-8B on RULER and LongBench V1/V2. Under shared parallel decoding, \textsc{Reprise} achieves 5.05$\times$ and 1.55$\times$ complete-generation speedups over Dual Cache on RULER 32K and LongBench V1 subsets, respectively, with an 8.59-point RULER score gain. In matched later-block tests with fixed trajectories and identical selected losses, selective replay matches the gradients of activation-checkpointed full-history reconstruction using only 8.7--17.6\% of its update time and 22.4--46.6\% of its peak GPU memory.
REPRISE is available at \url{https://anonymous.4open.science/r/REPRISE-1454/}.
\end{abstract}

\section{Introduction}
\label{sec:intro}
Diffusion large language models (DLLMs) generate text by repeatedly predicting masked tokens in a partially filled sequence \citep{nie2025llada}. Although block diffusion enables exact KV reuse across completed blocks \citep{arriola2025block}, cross-block bidirectional context can still improve generation quality in text infilling and full-sequence answer refinement \citep{arriola2026setdiffusion,chen2026speculativecorrection}. Bidirectional attention lets each prediction use context from both sides and allows one forward pass to fill multiple positions. As the answer develops, the model repeatedly processes the prompt to refresh its key--value (KV) states. For long-context tasks, these refreshes recompute representations for tens of thousands of prompt tokens across successive decoding steps, making prompt processing a substantial part of inference cost.

\begin{figure}[t]
\centering
\setlength{\abovecaptionskip}{3pt}
\includegraphics[width=\linewidth]{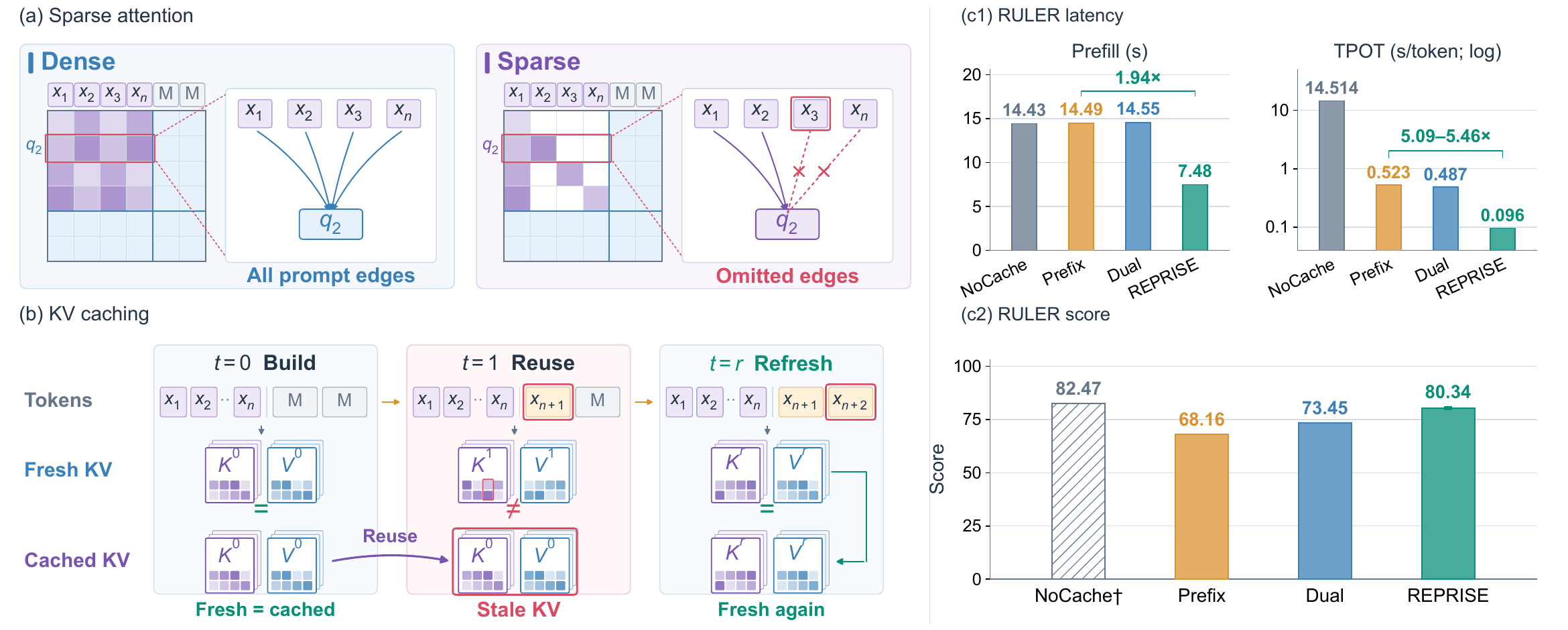}
\caption{\textbf{Adapting DLLMs to sparse cached execution.}
(a) Fresh dense versus sparse attention. (b) KV reuse as answers change; values are schematic. (c1) Prefill latency and TPOT on one RULER 64K input over 128 decoding steps (log-scale TPOT). (c2) RULER 64K scores. NoCache$^{\dagger}$ uses native threshold decoding; cached methods share the fixed-step protocol.}
\label{fig:overview}
\end{figure}

Sparse attention reduces prompt interactions (\figref{fig:overview}(a)) \citep{wang2025sparsed}; KV reuse avoids recomputing states at every step (\figref{fig:overview}(b)). Prefix and Dual Cache refresh at block boundaries \citep{liu2025dllmcache,wu2025fastdllm}. Combining sparsity and reuse accelerates inference \citep{song2026sparsedllm} but creates two linked challenges: \textbf{1) Quality under sparse, reused states.} Bidirectional prompt representations depend on the evolving answer, so reused KV differs from freshly computed states. More frequent refreshes reduce this mismatch at the cost of reprocessing the long prompt; sparse attention further alters the context used to construct KV. Both approximations can degrade prediction quality.

\textbf{2) Training through cache construction.} An early prompt cache supports later predictions as the answer changes. Fresh-state training does not directly supervise these reused-cache predictions, whose losses must reach the parameters that built the cache. Retaining every decoding step's graph increases time and memory. How can we preserve cache-construction gradients under sparse cached execution without retaining the full generation graph?

We address this question with \textsc{Reprise}, which combines dense-model distillation and selective replay. During training, the student generates with sparse attention and reused caches, while a frozen dense teacher provides targets for the student's current token sequence. On a fixed token trajectory, selective replay reconstructs the prompt cache and the computations required at the selected generation-refresh boundary and for the subsequent prediction. Because a generation refresh overwrites the previous generation KV states, replay can skip the earlier computations that built those overwritten states while preserving the gradient path from later prediction losses to prompt-cache construction.

Measurements show that prompt KV changes less than generation KV between adjacent decoding steps. Since prompts dominate long-context requests, \textsc{Reprise} refreshes them less often, reuses their KV while refreshing generation states more frequently, and reduces prompt-refresh cost with sparse attention. Learned updates are merged into model weights before deployment.

\leavevmode We evaluate \textsc{Reprise} on RULER and LongBench V1/V2. Across fixed-step phase probes from these benchmarks (two, three, and three inputs, respectively), \textsc{Reprise} achieves average time-to-first-token (TTFT) speedups of 1.74$\times$, 1.70$\times$, and 1.82$\times$ over Dual Cache, and average time-per-output-token (TPOT) speedups of 4.17$\times$, 2.99$\times$, and 3.31$\times$ (\appref{app:phase-timing}). Here TTFT measures the first token commitment; complete-generation results appear in \secref{sec:headline}. In \figref{fig:overview}(c2), its RULER 64K score exceeds Prefix and Dual by 12.18 and 6.89 points, respectively. The main contributions are summarized below.

\begin{itemize}[leftmargin=*, itemsep=0pt, topsep=4pt]
\item \textbf{Adaptation to sparse cached execution:} We study the mismatch between fresh sparse training and cached inference in bidirectional DLLMs, and propose \textsc{Reprise} to supervise predictions under sparse cached execution with a dense teacher. Matched RULER training controls establish the benefits of adaptation to reused states and gradients through prompt-cache construction.
\item \textbf{Selective replay using refresh dependencies:} We design selective replay for bidirectional decoding with prompt and generation caches constructed at different token states. It reconstructs the caches used by selected predictions and exploits generation-cache overwrites to omit computations that no longer affect the selected losses. With token trajectories and discrete decisions fixed, it preserves their gradients relative to full-history reconstruction while reducing reconstruction time and memory.
\item \textbf{Quality and efficiency improvements:} We evaluate task quality and inference efficiency, demonstrating inference speedups over cache baselines on RULER and LongBench and higher RULER scores. Matched training and fixed-trajectory replay controls assess cache adaptation, verify gradient agreement, and quantify memory and computation savings.

\end{itemize}

\section{Related Work}
\label{sec:related}
\textbf{Efficient DLLM inference.} SparseD and MAGE reuse selected attention patterns \citep{wang2025sparsed,kwon2026magev1}; Sparse-dLLM prunes cached context \citep{song2026sparsedllm}. Prefilling-dLLM partitions long prefixes into chunks and builds each chunk's KV cache once, then selects relevant chunks and tokens within them for decoding \citep{xiong2026prefillingdllm}. Focus-dLLM uses past token confidence to predict subsequent unmasking regions and prunes redundant attention computation while retaining attention sinks \citep{long2026focusdllm}. Both methods are training-free. KV reuse reduces recomputation through delayed caching \citep{ma2025dkvcache}, blockwise refresh \citep{wu2025fastdllm}, or adaptive updates \citep{liu2025dllmcache,jiang2026d2cache,nguyentri2026elasticcache}. FlashDLM combines caching with guided unmasking \citep{hu2026flashdlm}. Block Diffusion, discrete diffusion forcing, Fast-dLLM v2, and LLaDA2.0 use block-causal attention to support cached decoding (\citealp{arriola2025block,wang2026d2f,wu2026fastdllmv2}; {\citealp{bie2025llada2}}). \textsc{Reprise} retains bidirectional attention and all KV entries, and trains under sparse computation and approximate reuse.

\textbf{Training for approximate execution.} Self-distillation through time and CDLM reduce sampling steps \citep{deschenaux2025sdtt,kim2026cdlm}. MAGE v1 also studies sparse-aware fine-tuning \citep{kwon2026magev1}. TOPD supervises student-generated traces with reverse KL, and dOPSD uses later denoising states as self-teacher targets \citep{ren2026topd,dat2026dopsd}. Self Gradient Forcing reconstructs differentiable causal video context after a no-gradient rollout so that later losses can train historical KV states \citep{zhuang2026selfgradientforcing}. \textsc{Reprise} shares this training principle and addresses a different cache dependency structure: under global bidirectional attention, even fixed prompt tokens have KV states that depend on the evolving answer. Separate refresh schedules mix prompt and generation caches built at different token states. Selective replay reconstructs these states at their respective construction times and uses generation-cache overwrites to eliminate obsolete dependencies while preserving gradients through the reused prompt cache.

\section{Preliminaries}
\label{sec:execution}
\textbf{Notation and masked decoding.} Let $P$ and $G$ denote prompt and generation lengths, $N=P+G$, and $x_t$ the sequence before forward $t$, with zero-based positions. Prompt tokens remain fixed; generation positions start masked. Each forward predicts $p_\theta(\cdot\mid x_t,i)$ at masked positions using bidirectional context \citep{nie2025llada}, and a transfer rule writes selected predictions into $x_{t+1}$. Blockwise decoding fills positions within the active block according to prediction confidence \citep{wu2025fastdllm}.

\textbf{Sparse attention.} For a head of dimension $d$, $Q_t,K_t,V_t\in\mathbb R^{N\times d}$ are query, key, and value matrices, with positional transformations included in $Q_t,K_t$. A nonempty set $S_{t,i}\subseteq\{0,\ldots,N-1\}$ selects keys for query $q_{t,i}$ in scaled dot-product attention \citep{vaswani2017attention}:
\begin{equation}
o_{t,i}=\softmax\!\left(\frac{q_{t,i}K_{t,S_{t,i}}^\top}{\sqrt d}\right)V_{t,S_{t,i}}.
\label{eq:prelim-attention}
\end{equation}
Softmax normalizes over selected keys. Fresh dense attention recomputes all rows and uses all keys; sparse attention restricts $S_{t,i}$, often by token blocks.

\textbf{KV reuse and refresh.} At forward $t$, only rows in $\mathcal R_t$ refresh their cached KV; the rest are reused in Eq.~\ref{eq:prelim-attention}. Reuse is approximate because bidirectional prompt states depend on the evolving answer. Prefix Cache retains KV before the active block; Dual Cache also retains the masked suffix. Both refresh at block boundaries \citep{wu2025fastdllm}. \appref{app:proofs} bounds the local effects at a fixed query.

\section{Analysis of Sparse Cached Generation}
\label{sec:analysis}
We examine prompt-state stability, the cost of sparse refreshes, prediction mismatch under cache reuse, and the cost of training through cache construction.

\Needspace{5\baselineskip}
\subsection{Different update rates and sparse refreshes}
\label{sec:timing}
\textbf{Prompt KV stability.} Prior work exploits the temporal stability of prompt states for long-interval cache reuse \citep{liu2025dllmcache}. To check this observation in our setting, we measure adjacent-step changes in prompt and generation KV during fresh dense decoding on two 4K inputs.

\begin{figure}[!t]
\centering
\setlength{\abovecaptionskip}{3pt}
\includegraphics[width=\linewidth]{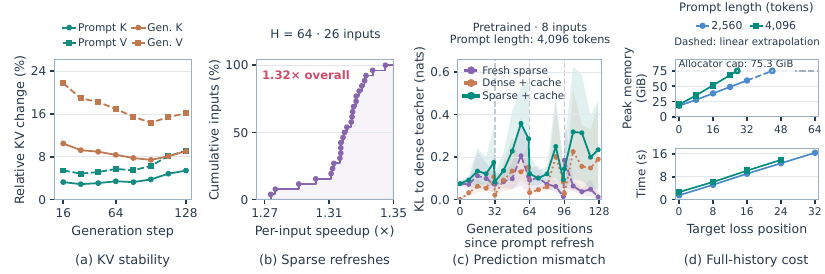}
\caption{\textbf{Diagnostics for sparse cached execution.}
(a) Adjacent-step K/V changes in prompt and generation regions during dense decoding on 4K inputs.
(b) Sparse-over-dense speedups on RULER 32K at prompt refresh interval $H=64$.
(c) Before-adaptation KL to a fresh dense teacher: eight fixed trajectories, 4,096-token prompts, $G=H=128$, $B=32$; shading: pointwise 95\% bootstrap intervals across inputs.
(d) Full-history reconstruction and backward with layerwise checkpointing on one fixed input. Solid markers: measurements; dashed lines: final-slope extrapolations to the memory cap; open markers: extrapolated intersections. Time covers memory-feasible runs. Protocols: \appref{app:cache-diagnostics}.}

\label{fig:analysis}
\end{figure}

As shown in \figref{fig:analysis}(a), prompt states change less than generation states for both K and V. Their mean relative changes are 3.73\% and 6.26\%, compared with 8.66\% and 17.15\% in the generation region. These measurements support a lower prompt refresh frequency. The measurement definition and sampling procedure are given in \appref{app:kv-stability}.

\textbf{Sparse prompt refreshes.} We compare dense and sparse attention at a fixed prompt refresh interval of $H=64$. Sparse attention partitions the prompt into 128-token blocks and uses pooled Q/K scores to guide key-block selection for each query block. It retains a nominal 25\% of prompt key blocks and dense generation interactions. Interactions involving the incomplete prompt tail also remain dense. The detailed selection rule is given in \secref{sec:selector} and \appref{app:selector}. As shown in \figref{fig:analysis}(b), it reduces mean request latency on 26 RULER 32K inputs from 30.98 to 23.51 seconds, a 1.32$\times$ speedup, with lower latency on every input. Cache reuse reduces the number of prompt refreshes, and sparsity reduces the cost of each refresh. The paired timing protocol is specified in \appref{app:timing}.

\subsection{Training for cache reuse}

\textbf{Prediction mismatch under cache reuse.} Without updating the pretrained weights, we compare fresh sparse predictions, dense cached predictions, and sparse cached predictions on eight inputs with 4,096-token prompts. For each input, all three policies share a fixed token trajectory collected in advance by sparse cached decoding, and are compared against a fresh dense teacher at the same token states and prediction positions. As shown in \figref{fig:analysis}(c), sparse cached predictions have a mean KL divergence of 0.179, compared with 0.084 for fresh sparse predictions. This difference shows that freshly recomputed sparse states do not fully capture prediction behavior under cache reuse, motivating adaptation under the actual sparse cached execution policy.

\textbf{Train cache construction through later losses.} For a fixed token trajectory, let $\phi$ denote the trainable parameters and $C(\phi)$ an earlier prompt cache. Here $\ell(\phi,C)$ is the distillation loss against a fresh dense teacher, computed by subsequent operations using parameters $\phi$ and the supplied prompt cache $C$. Write a later loss as $\mathcal L(\phi)=\ell(\phi,C(\phi))$, and let $J_C(\phi)$ denote the Jacobian of the cache with respect to the parameters. The gradient is
\begin{equation}
\nabla_\phi\mathcal L=\partial_\phi\ell+J_C(\phi)^\top\nabla_C\ell.
\label{eq:chain}
\end{equation}
The second term passes gradients from later losses through the cache to the parameters that built it. Preserving this learning signal requires retaining or rebuilding the gradient connections through the corresponding cache computations.

\leavevmode \textbf{Cost of full-history reconstruction.} A direct approach is to recompute the fixed token trajectory from its start to the target loss position, and then backpropagate. We measure this process on one fixed input with 2,560- and 4,096-token prompts, using activation checkpointing at every layer. As shown in \figref{fig:analysis}(d), for the 4,096-token prompt, moving the target loss position from 0 to 24 increases peak memory from 20.0 to 68.3\,GiB and time for reconstruction and backward from 2.60 to 13.90 seconds. With a 75.3\,GiB allocator cap on an A100 80GB, the first tested target positions to encounter OOM are 32 and 64 for the 4,096- and 2,560-token prompts, respectively. These measurements show that, in this setting, differentiable reconstruction of the full history rapidly increases training cost even with layerwise checkpointing. Selective replay retains cache-construction gradients by reconstructing only the computations required by selected losses, as described next.

\section{\textsc{Reprise}}
\label{sec:method}
\textsc{Reprise} uses separate prompt and generation refresh schedules and sparse attention for inference (\figref{fig:method}). Training collects student trajectories and replays selected predictions so their losses update both prompt-cache construction and its subsequent use.

\subsection{Sparse cached execution}
\label{sec:selector}
\begin{figure}[t]
\centering
\setlength{\abovecaptionskip}{3pt}
\includegraphics[width=\linewidth]{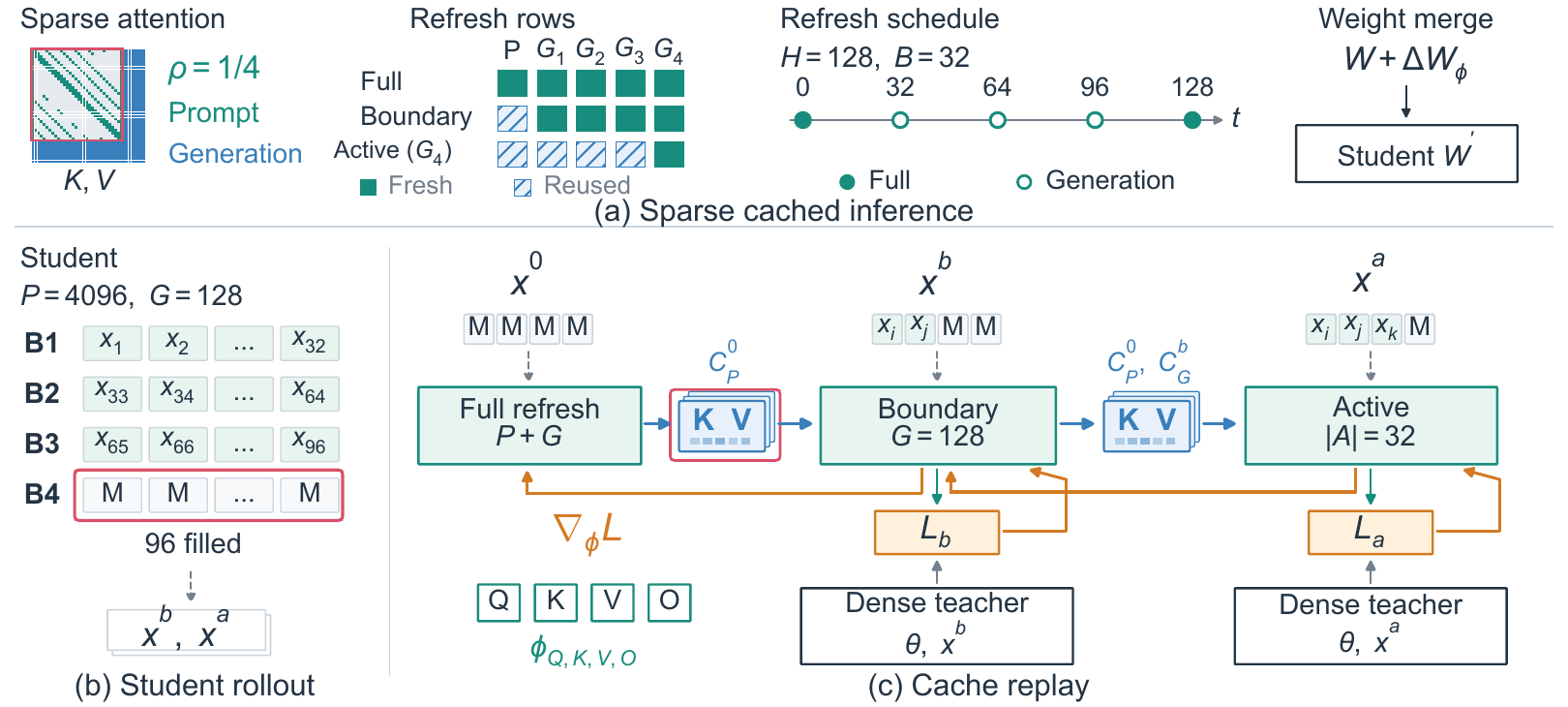}
\caption{\textbf{\textsc{Reprise} design.}
(a) Sparse cached execution (one token per forward). Filled/open markers denote full/generation-wide refreshes; $W'$ denotes merged weights.
(b) Saved student token states and logits.
(c) Differentiable replay at initialization $x^0$, generation boundary $x^b$, and the first subsequent active-block state $x^a$. Blue, dashed gray, and orange arrows denote cached states, saved tokens, and gradients. $P$: prompt rows; $G_i$: generation block $i$; M: mask.}

\label{fig:method}
\end{figure}

\textbf{Refresh prompt and generation states separately.} We allocate $G$ token positions for generation and divide them into blocks of $B=32$ positions. The prompt refresh interval is $H=128$ generation positions. As shown in \figref{fig:method}(a), full refreshes update both the prompt and generation regions, refreshes at other block boundaries update generation KV, and forward passes within a block recompute only its active rows.

With one token filled per forward pass, the active block at forward $t$ is $\mathcal A_t=[P+B\lfloor t/B\rfloor,\,P+B(\lfloor t/B\rfloor+1))$. The refresh set is
\begin{equation}
\mathcal R_t=\begin{cases}
[0,P+G), & t\bmod H=0,\\
[P,P+G), & t\bmod B=0\text{ and }t\bmod H\ne0,\\
\mathcal A_t, & \text{otherwise}.
\end{cases}
\label{eq:schedule}
\end{equation}
Each layer updates the specified KV rows before computing attention and reuses the remaining rows. Generation-wide refreshes cover both filled and masked positions. Under parallel decoding, the executor advances when the active block is complete and refreshes the prompt every $H/B=4$ completed blocks.

\textbf{Reduce the cost of full refreshes.} The attention selector partitions the prompt into 128-token blocks and uses pooled Q/K scores to select $\lceil n/4\rceil$ of the $n=\lfloor P/128\rfloor$ complete key blocks for each query block. All heads share the selection. The selector is recomputed at every layer and full refresh, including initialization. Full refreshes retain all KV entries and restrict attention between complete prompt blocks; the prompt tail and generation interactions remain dense. Exact selection and update rules are given in \appref{app:inference}.

Unlike prior work that derives sparse patterns from early dense computation and reuses them across decoding steps \citep{wang2025sparsed}, our selector estimates block importance directly from pooled Q/K and applies sparse attention from initialization, updating the selection at each full refresh. This avoids computing all token-pair attention scores for selection and a dense warm-up phase, directly reducing the cost of constructing and refreshing the prompt cache.

\subsection{Training with reused states}
\textbf{Collect student trajectories.} With pretrained weights $\theta$ frozen, we train low-rank updates $\phi$ to Q/K/V and output projections \citep{hu2021lora}. Without retaining the sampling graph, the student fills $G=128$ positions in four consecutive blocks, completing each before advancing and transferring one or more tokens per forward by confidence threshold.

We save token states and logits at each block boundary and the first subsequent active-block pass, when available (\figref{fig:method}(b)). Zero-indexed update $s$ selects block $s\bmod4$ and these passes as probes $\mathcal T$ for refresh and cache-reuse predictions, respectively.

\textbf{Supervise the same token state with fresh context.} At each probe $t$, the frozen teacher recomputes dense predictions without cache reuse from saved tokens $x_t$; differentiable replay evaluates the student on the same tokens using reconstructed cache $C_t$ and sparse attention. The sole loss is full-vocabulary KL at temperature 1, averaged over probes and masked positions $\mathcal M_t$ in the selected block:
\begin{equation}
\mathcal L(\phi)=\frac1{|\mathcal T|}\sum_{t\in\mathcal T}\frac1{|\mathcal M_t|}\sum_{i\in\mathcal M_t}
\KL\!\left(p_\theta^{\mathrm{dense}}(\cdot\mid x_t,i)
\,\|\,p_{\theta,\phi}^{\mathrm{sparse,cache}}(\cdot\mid x_t,C_t,i)\right).
\label{eq:loss}
\end{equation}

\subsection{Differentiable cache replay}
\textbf{Rebuild the prompt cache.} As shown in \figref{fig:method}(c), \textsc{Reprise} reconstructs the cache computations needed by the selected loss probes, holding the saved tokens, transfer decisions, and block selection fixed. The 128-position training window has one full refresh, at initialization. We rerun this initial forward pass with gradients enabled to rebuild prompt KV. Layerwise activation checkpointing reduces activation storage.

\textbf{Replay the selected boundary and active-block pass.} A selected prediction uses prompt KV from an earlier token state and generation KV from the latest generation refresh. Recomputing all KV from the current tokens would change this cached computation. We therefore rebuild prompt KV at its original construction state before replaying the selected generation refresh. At the selected generation refresh boundary, each layer overwrites all generation KV entries using the saved token state and rebuilt prompt cache. With saved tokens, transfer decisions, and attention selections fixed, this overwrite removes earlier generation-cache construction from the selected losses' dependencies. The prompt-cache dependency remains. Selective replay exploits this structure to omit overwritten computations while preserving the selected-loss gradient through prompt-cache construction. We then replay the first subsequent active-block pass, when available. For block zero, the initial full forward pass also serves as the boundary probe.

For the fourth block, replay rebuilds generation KV after 96 filled positions, then updates the 32 active rows.

Gradient preservation here concerns the same selected losses with the token trajectory, transfer decisions, and block selections held fixed. \appref{app:training} gives the full algorithm and verifies that replay reproduces the recorded predictions and preserves the intended gradient paths.

\subsection{Implementation and deployment}
\label{sec:controls}
With pretrained weights frozen, we train rank-8 attention-projection updates (0.105\% of backbone parameters) using 64 WikiText-2 articles \citep{merity2016wikitext}, 4K prompts, $G=128$ generation positions, and 64 AdamW updates. All variants share the data and update budget (\appref{app:training}). The same checkpoints are evaluated at every context length to assess transfer within UltraLLaDA's existing long-context capability.

Updates are merged into BF16 weights before deployment; teacher supervision and replay are confined to training. All trained variants share the sparse cached inference modules, refresh schedules, and selection rule (\figref{fig:method}(a)); their learned Q/K projections determine the selected attention blocks.

\leavevmode \textbf{Relation to block diffusion.} \textsc{Reprise} targets globally bidirectional DLLMs. Block-causal attention permits exact reuse of completed-block KV \citep{wu2026fastdllmv2,bie2025llada2}, but the current block still changes during denoising. We adapt LLaDA2.0-mini to intra-block KV reuse between periodic refreshes, keeping prompt prefill dense and completed-prefix KV fixed. Here $r$ denotes the number of denoising forward passes between complete current-block refreshes. A dense teacher supervises predictions at the same token states, while replay connects their losses to the latest block-cache construction. This combines exact cross-block reuse with trained approximate intra-block reuse. Results are in \secref{sec:block-diffusion}; refresh and replay details are in \appref{app:block-diffusion}.

\section{Evaluation}
\label{sec:experiments}

\subsection{Setup}
\label{sec:protocol}

\leavevmode \textbf{Model and baselines.} We evaluate UltraLLaDA-8B against Prefix, Dual, NoCache, and the public implementations of Prefilling-dLLM and Focus-dLLM \citep{ultrallada,nie2025llada,wu2025fastdllm,xiong2026prefillingdllm,long2026focusdllm}. Training-free baselines use pretrained weights. \textsc{Reprise} quality and training ablations report three-seed means and standard deviations; efficiency comparisons use the Seed~1 checkpoint. Learned updates are merged before deployment. RULER NoCache references use the native decoder, as specified in \tabref{tab:cache-quality}.

\leavevmode \textbf{Benchmarks and decoding.} Main quality comparisons use 104 inputs per setting at 32K, 64K, and 128K. RULER and LongBench V1 report equally weighted task means \citep{hsieh2024ruler,bai2024longbench}. Their cached evaluations transfer one token per forward and truncate at EOS for scoring; KV precision is BF16 at 32K/64K and FP8 at 128K. LongBench V2 uses FP16, a shared direct-option prompt, four output tokens, and a common answer extractor \citep{bai2025longbenchv2}, evaluating long-input, single-block short answers. Longer-generation RULER and V1 evaluations cover multi-block cache reuse and subsequent prompt refreshes. Full protocols and manifests are in \appref{app:cache-comparison} and \appref{app:ruler-matched}.

\leavevmode \textbf{Training controls.} Fresh sparse distillation, detached prompt-cache training, and \textsc{Reprise} share the teacher, data order, adaptation rank, seeds, 64-update budget, and deployment policy; each collects its own trajectories. A dense student trained with the same data, adaptation rank, seeds, and update budget is evaluated under both fresh dense inference and \textsc{Reprise} deployment. RULER ablations use 416 inputs each at 32K and 64K; LongBench ablations use 256 inputs across eight tasks. The dense-student control uses 26 RULER 32K inputs and the 256-input LongBench subset used for the long-context baseline comparisons. Differences use source-paired bootstrap intervals (\appref{app:training}, \appref{app:baselines}).

\leavevmode \textbf{Latency.} The RULER/V1 Prefix/Dual comparisons use shared confidence-threshold decoding with threshold 0.9, 32-position blocks, and EOS stopping after preceding positions are filled. Paired requests use the same GPU and BF16 KV. An untimed warmup precedes three timed runs; latency averages the final two. Complete-generation TTFT measures the first streamable output prefix, and TPOT amortizes the remaining generation time. V2 uses the four-token FP16 protocol above. Workload-specific settings, repetitions, phase probes, and the matched NoCache comparison are detailed in \appref{app:parallel-evaluation} and \appref{app:phase-timing}.

\subsection{Quality and inference efficiency}
\label{sec:headline}

\begin{table}[!ht]
\centering
\small
\setlength{\tabcolsep}{4pt}
\renewcommand{\arraystretch}{1.12}
\caption{Main benchmark results on 104-input subsets. RULER and V1 use equally weighted task scores; V2 reports accuracy (\%). \textsc{Reprise} reports the mean $\pm$ SD across three seeds. V2 uses shared direct-option decoding (\secref{sec:protocol}). RULER NoCache uses a native decoder ($^{\dagger}$) and a separate 208-input set at 128K ($^{\ddagger}$). Bold marks the best score among comparable methods, excluding these references. LongBench lengths are input caps.}
\label{tab:cache-quality}
\begin{tabular*}{\linewidth}{@{\extracolsep{\fill}}llrrrr@{}}
\toprule
\rowcolor{TableHeader}
Benchmark & Length & Prefix & Dual & NoCache & \textsc{Reprise}\\
\midrule
RULER & 32K & 69.79 & 73.17 & 83.11$^{\dagger}$ & \scorestd{\best{78.73}}{1.47}\\
 & 64K & 68.16 & 73.45 & 82.47$^{\dagger}$ & \scorestd{\best{80.34}}{0.60}\\
 & 128K & 49.55 & 48.37 & 71.39$^{\ddagger}$ & \scorestd{\best{67.70}}{0.34}\\
\midrule
LongBench V1 & 32K & 37.75 & 37.56 & \best{39.49} & \scorestd{38.32}{0.94}\\
 & 64K & 37.68 & 37.51 & \best{39.52} & \scorestd{38.38}{0.99}\\
 & 128K & 36.88 & 37.28 & \best{39.31} & \scorestd{38.90}{0.88}\\
\midrule
LongBench V2 & 32K & 32.69 & 32.69 & 29.81 & \scorestd{\best{34.62}}{0.96}\\
 & 64K & 35.58 & 35.58 & 29.81 & \scorestd{\best{35.90}}{1.47}\\
 & 128K & \best{35.58} & \best{35.58} & 31.73 & \scorestd{34.94}{1.11}\\
\bottomrule
\end{tabular*}
\end{table}

\leavevmode \textsc{Reprise} scores above Prefix and Dual in all tested RULER settings, with its largest advantage at 128K: 19.33 points over Dual. On LongBench V1, mean scores exceed both cache baselines and remain close to NoCache. On V2, mean accuracy exceeds NoCache at every cap and stays within two percentage points of Prefix and Dual, falling slightly below them at 128K. \tabref{tab:cache-quality} and \appref{app:v1-uncertainty} provide scores and paired confidence intervals.

\begin{table}[!ht]
\centering\small 
\setlength{\tabcolsep}{4pt}
\renewcommand{\arraystretch}{1.08}
\caption{\textbf{Quality and complete-generation latency.} Scores average tasks equally for RULER and LongBench V1; V2 reports accuracy (\%). Latency averages requests. Focus-dLLM uses its official fused attention implementation.}
\label{tab:parallel-quality-speed}
\begin{tabular*}{\linewidth}{@{\extracolsep{\fill}}llrr@{}}
\toprule
\rowcolor{TableHeader}
Benchmark & Method & Score $\uparrow$ & Time / s $\downarrow$\\
\midrule
RULER 32K & Prefix & 68.91 & 44.22\\
 & Dual & 74.87 & 43.54\\
 & Prefilling-dLLM & 33.97 & 126.65\\
 & Focus-dLLM & 67.50 & 52.07\\
\rowcolor{RepriseTint}
 \cellcolor{white} & \textsc{Reprise} & \textbf{83.46} & \textbf{8.62}\\
\midrule
LongBench V1 & Prefix & 40.52 & 5.20\\
 & Dual & 40.46 & 4.67\\
 & Prefilling-dLLM & 43.55 & 45.78\\
 & Focus-dLLM & 42.46 & 8.22\\
\rowcolor{RepriseTint}
 \cellcolor{white} & \textsc{Reprise} & 42.51 & 2.71\\
\midrule
 LongBench V2 & Prefix & 32.69 & 5.52\\
 & Dual & 32.69 & 7.43\\
 & Prefilling-dLLM & 31.73 & 182.96\\
 & Focus-dLLM & \textbf{34.62} & \textbf{5.12}\\
\rowcolor{RepriseTint}
 \cellcolor{white} & \textsc{Reprise} & 33.65 & 6.42\\
\bottomrule
\end{tabular*}
\vspace{4pt}
\begin{minipage}{\linewidth}\fontsize{8}{9.5}\selectfont
 Entries combine decoding settings; V1 also combines two subsets. Speedup ratios use matched pairs; corresponding \textsc{Reprise} scores, times, and configurations are provided in \appref{app:table2-paired}.
\end{minipage}
\end{table}

\leavevmode Under shared parallel decoding, \textsc{Reprise} gives a 5.05$\times$ speedup over Dual on RULER with an 8.59-point score gain and the same mean number of forward evaluations. The paired 24-input V1 comparison gives a 1.55$\times$ speedup. Speedups vary little across three timed repetitions; paired scores, intervals, and timing results are in \appref{app:parallel-evaluation}.

\leavevmode Against the long-context baselines under their matched decoding settings, \textsc{Reprise} is faster and scores higher on RULER. On V1, it trades a small score reduction for lower latency versus Prefilling-dLLM and achieves comparable quality at lower latency than Focus-dLLM. On V2 at 32K, it is 28.50$\times$ faster than Prefilling-dLLM with higher accuracy. Focus-dLLM achieves higher accuracy and lower latency (\tabref{tab:parallel-quality-speed}). Further length comparisons are in \appref{app:table2-v2-length}. Shared-SDPA comparisons and repeated backend measurements are in \appref{app:focus-backends}.

\leavevmode Prefilling-dLLM's UltraLLaDA implementation repeatedly masks query tokens to score candidate chunks. On V2, this requires about 240 scoring forwards per request before producing only four output tokens, making the upfront cost difficult to amortize. \appref{app:prefilling-scoring-work} reports the call breakdown.

\leavevmode On the ablation sets, \textsc{Reprise}'s RULER 32K score lies between those of the adapted SparseD and dLLM-Cache implementations. On the eight-task LongBench subset, it achieves similar scores and lower latency than both. Implementation details and full results are in \appref{app:baselines} and \appref{app:auxiliary}.

\begin{figure}[t]
\centering
\setlength{\abovecaptionskip}{3pt}
\includegraphics[width=\linewidth]{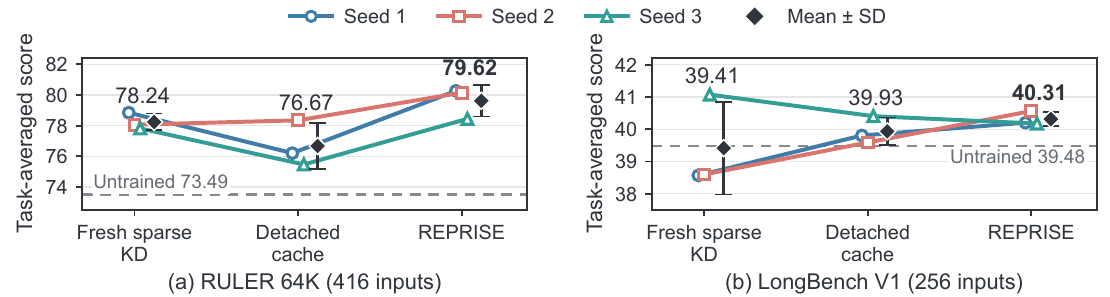}
\caption{\textbf{Training controls under a shared inference policy.} (a) RULER 64K, 416 inputs. (b) Eight-task LongBench V1, 256 inputs. Colored lines pair three training seeds across objectives; black diamonds/error bars show their mean/sample SD; gray dashed lines mark the untrained model.}
\label{fig:costs}
\end{figure}

\FloatBarrier

\subsection{Training ablations and cost}
\label{sec:mechanism}

\leavevmode Under a shared deployment policy (\figref{fig:costs}), \textsc{Reprise} exceeds fresh sparse distillation and detached prompt-cache training on RULER 64K by 1.38 and 2.95 points, respectively; both paired confidence intervals exclude zero. Gains hold for every matched seed at both tested RULER lengths. These controls support training with reused states and retaining prompt-cache gradients on RULER; per-seed scores and paired intervals are in \appref{app:results} and \appref{app:natural-fresh-control}. These controls distinguish adaptation to fresh sparse states, adaptation to cache reuse, and the role of cache-construction gradients, providing direct evidence for \textsc{Reprise}'s training design.

\leavevmode Under the same \textsc{Reprise} deployment policy, \textsc{Reprise} training exceeds same-budget dense-student distillation by 11.03 points on RULER 32K and 2.32 points on LongBench V1; both paired confidence intervals exclude zero. With fresh dense inference, the dense student scores 87.05 and 41.36, respectively. \tabref{tab:dense-student} reports all three seeds under both inference policies. The dense control starts from the teacher weights with zero initial KL; its optimization behavior and paired intervals are detailed in \appref{app:dense-student-control}.

\begin{table}[!ht]
\centering\footnotesize
\setlength{\tabcolsep}{3pt}
\renewcommand{\arraystretch}{1.05}

\caption{Same-budget dense-student control. RULER 32K uses 26 inputs; V1 uses 256.}
\label{tab:dense-student}
{
\begin{tabular*}{\linewidth}{@{\extracolsep{\fill}}lllrrrr@{}}
\toprule
 Benchmark & Training & Inference & Seed~1 & Seed~2 & Seed~3 & Mean $\pm$ SD\\
\midrule
 RULER 32K & Dense student & Fresh dense & 86.92 & 87.31 & 86.92 & $87.05\pm0.22$\\
 & Dense student & \textsc{Reprise} & 71.67 & 66.86 & 73.46 & $70.66\pm3.41$\\
 & \textsc{Reprise} & \textsc{Reprise} & 83.46 & 82.05 & 79.55 & $81.69\pm1.98$\\
\midrule
 LongBench V1 & Dense student & Fresh dense & 41.01 & 41.62 & 41.44 & $41.36\pm0.31$\\
 & Dense student & \textsc{Reprise} & 39.87 & 38.38 & 39.63 & $39.29\pm0.80$\\
 & \textsc{Reprise} & \textsc{Reprise} & 42.51 & 41.62 & 40.70 & $41.61\pm0.91$\\
\bottomrule
\end{tabular*}}
\end{table}

\leavevmode We compare selective replay with activation-checkpointed full-history reconstruction on identical fixed trajectories and selected losses. Gradients agree exactly in all jointly feasible configurations and all three repetitions. For later-block probes with 512-token prompts, selective replay uses 8.7--17.6\% of the reference update time and 22.4--46.6\% of its peak GPU memory; first-block costs are similar. With 4,096-token prompts, replay fits in memory for configurations where the reference runs out of memory. Generation-length and probe-position results, absolute training time, and the measurement protocol are in \appref{app:training} and \appref{app:replay-cost}.

\subsection{Refresh frequency and sparse attention}
\label{sec:refresh-timing}

\leavevmode \tabref{tab:refresh-timing} compares matched fixed-step runs: fewer refreshes and sparsity lower latency, while untrained sparsity reduces quality. \textsc{Reprise} achieves the highest mean score and a 2.99$\times$ speedup over dense caching at $H=32$. It changes both weights and refresh frequency; \secref{sec:mechanism} isolates training effects. Under shared sparse selection and parallel decoding, more frequent refreshes of the unadapted model do not recover \textsc{Reprise}\textquotesingle s quality--latency operating point at $H=128$ on the evaluated inputs. Relative to untrained $H=32$, it gains 12.24 and 5.29 points on RULER and V1 while achieving 3.31$\times$ and 1.30$\times$ complete-generation speedups, respectively. Full comparisons and timing details are in \appref{app:refresh-tradeoff} and \appref{app:timing}.

\par\noindent\begin{minipage}{\linewidth}
\makeatletter\def\@captype{table}\makeatother
\centering\small
\setlength{\tabcolsep}{3pt}
\renewcommand{\arraystretch}{1.05}
\caption{\textbf{Repeated RULER 32K timing with KV caching.} Refreshes include initialization.}
\label{tab:refresh-timing}
\begin{tabular*}{\linewidth}{@{\extracolsep{\fill}}lrrrrrr@{}}
\toprule
& Dense & Dense & Sparse & \multicolumn{3}{c}{\textsc{Reprise}}\\
\cmidrule(lr){5-7}
& & & & Seed~1 & Seed~2 & Seed~3\\
\midrule
Refresh interval $H$ & 32 & 64 & 64 & 128 & 128 & 128\\
Full refreshes & 8 & 4 & 4 & 2 & 2 & 2\\
Score & 71.54 & 71.54 & 67.37 & 82.56 & 84.10 & 80.26\\
Mean time (s) & 51.29 & 30.98 & 23.51 & 17.15 & 17.19 & 17.06\\
\bottomrule
\end{tabular*}
\end{minipage}\par

\subsection{Cache adaptation in block diffusion}
\label{sec:block-diffusion}
\leavevmode We adapt LLaDA2.0-mini with one training seed and 32 rank-8 updates on 128 examples with 32K contexts. All configurations share dense prefill, BF16 precision, SDPA attention, and decoding rules. \tabref{tab:block-diffusion} reports task-averaged scores and mean complete-request latency, including prefill, on 24 fixed RULER inputs and 24 fixed LongBench V1 inputs. Protocols are in \appref{app:block-diffusion}.

\begin{table}[!ht]
\centering\small
 
\setlength{\tabcolsep}{4pt}
\renewcommand{\arraystretch}{1.08}
\caption{Intra-block cache adaptation on LLaDA2.0-mini. $r$ counts denoising calls between complete current-block refreshes. All rows use the same decoder and dense prefill; times include the entire request.}
\label{tab:block-diffusion}
{
\begin{tabular*}{\linewidth}{@{\extracolsep{\fill}}lcrrrr@{}}
\toprule
& & \multicolumn{2}{c}{RULER} & \multicolumn{2}{c}{LongBench V1}\\
\cmidrule(lr){3-4}\cmidrule(lr){5-6}
Configuration & $r$ & Score & Time / s & Score & Time / s\\
\midrule
Fresh current-block KV & 1 & 90.00 & 4.07 & 50.86 & 10.22\\
Untrained reuse & 2 & 92.50 & 3.70 & 52.51 & 8.57\\
Untrained reuse & 4 & 76.46 & 3.82 & 50.07 & 7.81\\
Cache-adapted reuse & 4 & 81.67 & 3.73 & 51.39 & 8.04\\
\bottomrule
\end{tabular*}}
\end{table}

Under the same $r=4$ policy, adaptation improves RULER and LongBench V1 scores by 5.21 and 1.31 points, respectively. The adapted model achieves 1.09$\times$ and 1.27$\times$ complete-request speedups over refreshing the current block at every step. Protocols are in \appref{app:block-diffusion}.

\FloatBarrier
\Needspace{12\baselineskip}
\section{Conclusion}
\label{sec:conclusion}
\textsc{Reprise} adapts bidirectional DLLMs to sparse attention and KV reuse through dense-model distillation and selective replay. On fixed trajectories, in later-block tests feasible for both methods, selective replay uses only 8.7--17.6\% of the update time and 22.4--46.6\% of the peak GPU memory required by full-history reconstruction, while preserving the gradients of the selected losses. With this training approach, under shared parallel decoding, \textsc{Reprise} achieves a 5.05$\times$ speedup and an 8.59-point score gain over Dual on RULER 32K, and a 1.55$\times$ speedup on LongBench V1.

\section*{AI use statement}
\addcontentsline{toc}{section}{AI use statement}
Large language models were used to assist with manuscript writing, translation, and language polishing. The authors take full responsibility for the final content of this paper.

\apptocmd{\bibsection}{\addcontentsline{toc}{section}{References}}{}{\PackageError{draft}{Could not add bibliography bookmark}{Check the bibliography heading.}}
\bibliography{references}
\bibliographystyle{iclr2027_conference}
\clearpage
\appendix
\section{Inference specification}
\label{app:inference}
\subsection{Notation and transfer semantics}
\begin{table}[h]
\centering\small
\caption{Notation and execution settings. Refresh intervals are measured in generation positions.}
\begin{tabularx}{\linewidth}{lX}
\toprule
Symbol or configuration & Meaning\\
\midrule
$P$, $G$ & Prompt token count and allocated generation token count\\
$B=32$ & Active generation block size\\
$H=128$ & Prompt refresh interval\\
Generation refresh & Update all generation KV at each 32-position boundary\\
Sparse prompt attention & Retain $\lceil n/4\rceil$ of $n$ complete prompt key blocks per query block\\
REPRISE & Explicit reused prompt KV connections remain differentiable\\
Detached prompt cache & The explicit incoming prompt KV slices are detached at consumers\\
Fresh sparse distillation & Student loss probes recompute the full current state without old KV\\
Dense cached & Dense attention with approximate $H=128$, $B=32$ caching\\
Fresh dense & Dense attention and all transformer rows recomputed each forward\\
\bottomrule
\end{tabularx}
\end{table}

During the fixed-budget evaluation, the raw-logit argmax determines a predicted token at each masked position of the active block. Its confidence is computed by an FP64 softmax. The highest-confidence eligible position is transferred, breaking ties by the earliest position. Invalid outputs, nonfinite values, or a still-masked completed canvas fail validation. The fixed generation budget is retained even after an EOS prediction. For scoring, the prefix before the first EOS is decoded with special tokens skipped, then processed by the task's prescribed normalization and metric.

\begin{center}
\fbox{\begin{minipage}{0.94\linewidth}\small
\textbf{Algorithm 1. Fixed-step sparse cached generation}\par\medskip
\textbf{Input} prompt tokens, positive budget $G$ divisible by $B=32$, $H=128$.\par
1. Initialize $x=[\mathrm{prompt},\mathrm{MASK}^{G}]$ and empty layer caches.\par
2. For $t=0,\ldots,G-1$, identify the active block and $\mathcal R_t$ in Eq.~\eqref{eq:schedule}.\par
3. Embed $x[\mathcal R_t]$ and, in every transformer layer, perform the following.\par
\quad a. Project normalized rows to Q/K/V; apply absolute-position RoPE to Q/K.\par
\quad b. Replace their KV entries, retaining all other cached entries.\par
\quad c. At a full refresh with $P\ge4096$, select prompt-core blocks and apply\par
\qquad sparse prompt-core attention with dense tail and generation interactions.\par
\quad d. Otherwise attend densely from $\mathcal R_t$ to all cached keys.\par
\quad e. Apply output projections, residual updates, and the row-local MLP.\par
4. Evaluate final-normalized vocabulary logits for the active block only.\par
5. Transfer one eligible highest-confidence prediction into $x$.\par
6. Validate and return all $G$ token IDs; truncate at EOS only for scoring.
\end{minipage}}
\end{center}

A newly filled token affects its representation when its row is next recomputed. Generation-wide refreshes update filled and masked positions under bidirectional attention.

\subsection{Model configuration and numerical backends}
Base weights and tokenizer use \texttt{relaxe-system-lab/UltraLLaDA} revision \texttt{a02bb0490ddbe810bc3ac0deb667ed8fac2e8d47}. The model has 32 layers, hidden width 4,096, 32 query and KV heads, MLP width 12,288, and vocabulary size 126,464. Embeddings and the output head are untied. MASK and EOS have IDs 126336 and 126081. RoPE uses base 281,000,000 with FP32 rotations cast back to BF16. The rotary table starts at the configured \texttt{max\_sequence\_length}=4096 and extends to the requested length, without position interpolation or changing the base. 

The BF16 control evaluations use PyTorch 2.9.1+cu128, CUDA 12.8, driver 550.54.14, and an A800-SXM4-80GB. Requests run serially on one GPU, with BF16 weights/KV and TF32 matrix multiplication disabled. Sparse prompt attention uses FlashInfer's block-sparse \texttt{fa2} backend and a 128 MiB workspace; dense remainder attention and state merging use its prefill and merge operators \citep{ye2025flashinfer}. Other dense calls use PyTorch SDPA without a forced backend.

\subsection{Exact pooled selector}
\label{app:selector}
Let $n=\lfloor P/128\rfloor$, $N_h$ be the number of query heads, and $d$ their head dimension. The prompt core consists of its first $128n$ positions. Within each complete block, take four contiguous 32-token groups. For head $h$, query block $a$, key block $b$, and groups $u,v\in\{1,2,3,4\}$, denote the FP32 means of post-RoPE Q/K by $\bar q_{hau}$ and $\bar k_{hbv}$. The block importance is
\begin{align}
z_{haub}&=\max_v \frac{\bar q_{hau}^{\top}\bar k_{hbv}}{\sqrt d},\\
w_{ab}&=\frac1{4N_h}\sum_{h,u}\frac{\exp z_{haub}}{\sum_{b'}\exp z_{haub'}}.
\end{align}
For each query block $a$, the mandatory indices are the valid members of $\{0,n-1,a-1,a,a+1\}$. Set their importance to positive infinity and retain the top $m=\lceil n/4\rceil$ indices with a stable descending sort. Ties select the lower key-block index. The retained indices are sorted for the sparse operator. The budget of $m$ retained indices includes the mandatory set. With the deployed dense fallback for $P<4096$, the mandatory set fits in the budget. Ranking is under stop-gradient.

The selector is recomputed at every full refresh and every layer. The selection is shared across heads, while Q/K/V values remain head-specific. The complete prompt tail is retained at its original length. For core query rows, block-sparse attention over core keys and dense attention over tail/generation keys are combined using their log-sum-exp normalizers. Tail and generation query rows use dense attention to all keys. The partition follows an exact softmax identity on the selected graph in real arithmetic.

\subsection{Static work and retained memory}
Under one-token transfer, assume $G$ and $H$ are positive multiples of $B$, as in our fixed-budget evaluation. Let $L=P+G$. Full refreshes, including initialization, number $F=\lceil G/H\rceil$. The remaining generation-wide refreshes number $A=G/B-F$, and active-block forwards number $U=G-G/B$. The recomputed query rows per layer are
\begin{equation}
W_Q=FL+AG+UB.
\end{equation}
At a full refresh, the number of logical attention edges per head is
\begin{equation}
E_{\mathrm{full}}=L^2-n(n-m)128^2,
\qquad W_E=F E_{\mathrm{full}}+AGL+UBL.
\end{equation}
Set $m=n$ for dense fallback. Tails and generation interactions remain dense. At fixed $P,G,B,H$, $W_Q$ and KV storage remain constant as $m$ varies, and $W_E$ changes with $m$. Converting these query-row and attention-edge counts to FLOPs or latency also requires the costs of selection, projections, MLPs, vocabulary heads, planning, merging, and memory traffic.

The method stores all KV entries. With $N_\ell$ layers, $N_{\mathrm{KV}}$ KV heads of the same dimension $d$, and $b$ bytes per element, the cache requires
\begin{equation}
M_{\mathrm{KV}}=2N_\ell L N_{\mathrm{KV}}d b.
\end{equation}
For 32 layers, 32 KV heads, $d=128$, BF16, and an illustrative 130,704-token prompt plus 256 generation positions, this is approximately 63.95 GiB. The 8,015,581,184 BF16 parameters add approximately 14.93 GiB. Together, the weights and KV occupy 78.88 GiB before activations and workspaces, leaving little device memory for the remaining 128K computation.

\subsection{Repeated timing diagnostic}
\label{app:timing}
As shown in \figref{fig:analysis}(b), sparse attention at $H=64$ reduces mean request latency from 30.98 to 23.51 seconds on 26 paired RULER inputs, a 1.32$\times$ speedup. Prompt refresh intervals of $H=32$, $64$, and $128$ require eight, four, and two full refreshes, respectively. The trained $H=128$ configuration averages 17.13 seconds. \tabref{tab:timing} reports the complete repeated measurements.

The repeated timing experiment uses 26 RULER 32K inputs, two per task, with $G=256$ and $B=32$. Each of six configurations runs three times per input. We discard the first run as warm-up and average the remaining two. The dense configurations use KV caching with their specified refresh intervals. Execution order is specified in \appref{app:statistics}.

\begin{table}[H]
\centering
\fontsize{10}{12}\selectfont
\setlength{\tabcolsep}{3pt}
\renewcommand{\arraystretch}{1.10}
\caption{\textbf{Repeated RULER 32K timing.} Mean request latency on 26 inputs, averaged over the second and third repetitions. Dense configurations use KV caching.}
\label{tab:timing}
\begin{tabularx}{\linewidth}{@{}l*{6}{>{\raggedleft\arraybackslash}X}@{}}
\toprule
\rowcolor{TableHeader}
& Dense & Dense & Sparse & \multicolumn{3}{c}{REPRISE $H=128$}\\
\cmidrule(lr){5-7}
Setting & $H=32$ & $H=64$ & $H=64$ & Seed~1 & Seed~2 & Seed~3\\
\midrule
\mbox{Score} & \mbox{71.54} & \mbox{71.54} & \mbox{67.37} & \mbox{82.56} & \mbox{84.10} & \mbox{80.26}\\
Seconds & 51.29 & 30.98 & 23.51 & 17.15 & 17.19 & 17.06\\
\bottomrule
\end{tabularx}
\end{table}

\begingroup
\raggedbottom
\subsection{\texorpdfstring{Refresh interval and quality under parallel decoding}{Refresh interval and quality under parallel decoding}}
\label{app:refresh-tradeoff}
We compare the untrained backbone and the \textsc{Reprise} checkpoint trained with Seed~1 at prompt-refresh intervals of 32, 64, and 128 tokens. All six configurations use the same sparse selection rule, BF16 weights and KV, BSR/SDPA executor, confidence threshold of 0.9, 32-token blocks, and stopping rule. The 26 RULER 32K and 24 LongBench V1 inputs are those of the parallel-decoding study in \secref{sec:protocol}; configurations are paired on the same physical GPU for each input. The checkpoint was trained at $H=128$ and is evaluated at the other intervals without retraining.

An untimed shape-matched warmup precedes three timed repetitions per input and configuration. Latency averages the final two repetitions. Scores use the official task metrics with equal task weighting; outputs are identical across repetitions, which are not counted as additional quality samples. \tabref{tab:refresh-tradeoff} reports complete-generation results under parallel decoding, separately from the fixed-256-forward measurements in \tabref{tab:timing}.

\begin{table}[H]
\centering\small

\setlength{\tabcolsep}{4pt}
\renewcommand{\arraystretch}{1.05}
\caption{\textbf{Quality and latency across prompt-refresh intervals.} RULER 32K uses 26 inputs and LongBench V1 uses 24 inputs. Time is mean complete-generation latency in seconds. All trained rows use the same checkpoint.}
\label{tab:refresh-tradeoff}
\begin{tabular*}{\linewidth}{@{\extracolsep{\fill}}lrrrrr@{}}
\toprule
 Model & $H$ & \multicolumn{2}{c}{RULER 32K} & \multicolumn{2}{c}{LongBench V1}\\
\cmidrule(lr){3-4}\cmidrule(lr){5-6}
 & & Score & Time (s) & Score & Time (s)\\
\midrule
 Untrained & 32 & 71.22 & 28.49 & 36.49 & 3.93 \\
Untrained & 64 & 71.22 & 15.29 & 35.94 & 3.23 \\
Untrained & 128 & 71.22 & 8.68 & 35.02 & 2.87 \\
\midrule
\textsc{Reprise} & 32 & 85.90 & 28.57 & 42.64 & 3.96 \\
\textsc{Reprise} & 64 & 83.46 & 15.24 & 41.97 & 3.25 \\
\textsc{Reprise} & 128 & 83.46 & 8.62 & 41.77 & 3.02 \\
\bottomrule
\end{tabular*}
\end{table}
\endgroup

\section{Training details and intervention checks}
\label{app:training}
\subsection{Data, parameters, and optimization}
The 64 WikiText-2-raw training articles each supply 4,096 contiguous prompt tokens and an initially masked 128-position continuation. Every Q/K/V/output projection in the 32-layer frozen backbone receives a rank-8 FP32 branch with update $\Delta W=W_{\mathrm{up}}W_{\mathrm{down}}$. The down and up matrices have shapes $8\times4096$ and $4096\times8$. The scale is one, with no additional division by rank. Down matrices use PyTorch's Kaiming uniform initialization with $a=\sqrt{5}$; up matrices start at zero. Dropout is disabled. Only the 8,388,608 adaptation parameters are optimized, approximately 0.105\% of the 8,015,581,184 frozen backbone parameters.

We use the \texttt{Salesforce/wikitext} repository, configuration \texttt{wikitext-2-raw-v1}, train split, at revision \texttt{b08601e04326c79dfdd32d625aee71d232d685c3}. First-level headings reconstruct 629 articles. We exclude an entire article if it shares a contiguous 13-word span with the archived LongBench context/question inputs or either of two archived RULER 128K input sets. Words use NFKC normalization, case folding, and ASCII alphanumeric extraction; answers and scores are not used. This removes 118 articles.

With seed 70908311, SHA256 ordering of whole-article hashes and greedy title/span deduplication select eight admission, 16 development, then 64 training articles. Articles shorter than 4,224 tokens or containing special tokens are skipped. A separate hash selects each contiguous 4,224-token window, without padding or a chat template. Adaptation uses the first 4,096 tokens as its prompt and teacher predictions as its targets. All nine training runs consume the same 64 article IDs once in the same order.

\leavevmode The literal-span check finds no exact-text overlap with the 8,437 registered inputs.

Each run performs 64 single-article AdamW updates with constant learning rate $10^{-4}$, $(\beta_1,\beta_2)=(0.9,0.999)$, optimizer $\varepsilon=10^{-8}$, zero weight decay, and gradient norm clipping at one. AMSGrad is disabled. All nine training runs use PyTorch 2.9.1 with CUDA 12.8. Seed~1, Seed~2, and Seed~3 correspond to random seeds 202609151, 202609152, and 202609153, respectively. We evaluate every final checkpoint, with no selection by test or validation scores.

\subsection{Trajectory collection and bounded replay}
The student fills four 32-position blocks. At each boundary or active-block call, it transfers all masked positions with confidence at least 0.9, always including the highest-confidence masked position. Predictions use the raw-logit argmax; confidence uses FP64 softmax, with earliest-position tie breaking. Each block permits at most 32 forwards. Recorded training rollouts use 38--128 forwards. We save boundary states/logits, the first active state/logits when present, and the transfer trace.

Zero-based update $s\in\{0,\ldots,63\}$ selects block $b=s\bmod4$. Replay begins at the initial full prompt refresh, the only one in the training window. For $b>0$, replay reconstructs every generation KV entry at every layer at the selected boundary, using the saved tokens and earlier prompt KV. The first active-block probe then reads this reconstructed boundary cache. The teacher uses each full saved token state with original weights and fresh dense attention. FP32 full-vocabulary KL first averages masked positions within each probe and then assigns equal weight to each probe mean. Each update uses the boundary probe and, when available, the first active-block probe. The backward pass holds the discrete rollout fixed.

\begin{center}
\fbox{\begin{minipage}{0.94\linewidth}\small
\textbf{Algorithm 2. One cached-student distillation update}\par\medskip
1. Collect a no-gradient rollout using the current student and sparse cache policy.\par
2. Select block $b=s\bmod4$; recover its boundary and any first active state.\par
3. Recompute the initial full forward with gradients and checkpointed layers.\par
\quad For $b=0$, this is also the boundary probe. For $b>0$, replay its saved\par
\quad boundary, updating all 128 generation rows while retaining prompt KV.\par
4. If a first active state exists, replay its 32 query rows using the boundary cache.\par
\quad For the detached control, concatenate detached prompt KV slices with\par
\quad attached generation KV slices at every cache input in steps 3--4.\par
5. Require replay logits to equal the recorded logits with zero tolerance.\par
6. Compute fresh dense teacher logits at each identical current token state.\par
7. Evaluate Eq.~\eqref{eq:loss}, backpropagate, clip gradients, and update adapters.
\end{minipage}}
\end{center}

For fresh sparse distillation, a full-input sparse student forward replaces steps 3--5 at each saved loss probe. Each student collects its own trajectory. Teacher and student inputs match within a probe; trajectories, masked-position sets, and teacher distributions can vary across training methods.

\subsection{Prompt-cache gradient control}
At a cache consumer, the control transforms each KV tensor $X$ as
\begin{equation}
X\longmapsto\operatorname{concat}\bigl(\sg(X_{:P}),X_{P:}\bigr).
\end{equation}
The intervention detaches the explicit incoming prompt KV slices while preserving their forward values, direct fresh-refresh losses, and gradients through generation-cache slices. Generation entries can depend on earlier prompt computation and retain those indirect gradient paths.

Before training, we check the gradient intervention using common pretrained weights and a common saved trajectory, without an optimizer update. Both variants produce loss 0.11530317. The monitored prompt-key gradient norm is 0.03127342 with the cache attached and exactly zero with it detached. Total adapter gradient norms are 0.45732787 and 0.27567557. A Jacobian test confirms that generation-cache slices remain attached. The fresh sparse distillation control is checked separately for finite nonzero gradients and the absence of incoming cache in its student loss calls.

Independent CPU recomputation of the first and last AdamW updates across all nine models gives a maximum parameter discrepancy of $1.862645149\times10^{-9}$, below the $2\times10^{-7}$ tolerance. Validation also checks final checkpoint tensors, gradient consistency with and without checkpointing, finite gradients, and exact replay of reference logits.

\subsection{Training and deployment differences}
Training stores pre-RoPE BF16 KV and uses deterministic math SDPA. Its FP32 adapter branch output is cast to BF16 before addition to the base projection. Deployment forms $\operatorname{BF16}(\operatorname{FP32}(W)+W_{\mathrm{up}}W_{\mathrm{down}})$, with the product and sum computed in FP32, and uses post-RoPE KV and optimized kernels. The auxiliary control studies use BF16 KV; the RULER and V1 128K-cap comparisons store old KV in FP8, as specified in \appref{app:cache-comparison}. The folded and separate-branch implementations can differ numerically. The training sampler transfers tokens above a confidence threshold; fixed-budget evaluation transfers one token per forward.

\tabref{tab:traincost} reports the measured training time for all nine runs. Each time is the sum of per-update wall-clock intervals, including trajectory collection, student and teacher forwards, backward computation, optimizer work, synchronization, the final validation check, and the first/last pre-update snapshot writes. Model loading, pre-run validation, post-update logging and snapshot writes, time between updates, and exploratory runs are excluded. Fresh sparse distillation was measured in a separate runtime batch from the two cached-training variants.
\begin{table}[h]
\centering\small
\caption{Training-loop time for the three training variants and all three seeds. Each run uses 64 updates.}
\label{tab:traincost}
\begin{tabular}{lrrr}
\toprule
Seed & REPRISE (s) & \shortstack{Detached prompt\\cache (s)} & \shortstack{Fresh sparse\\distillation (s)}\\
\midrule
 Seed~1 & 1010.56 & 993.40 & 1150.00\\
Seed~2 & 998.11 & 1003.00 & 1148.86\\
Seed~3 & 987.20 & 998.29 & 1138.72\\
\midrule
Total GPU-hours & 0.832 & 0.832 & 0.955\\
\bottomrule
\end{tabular}
\end{table}

\begingroup
\raggedbottom
\subsection{\texorpdfstring{Selective replay correctness and cost}{Selective replay correctness and cost}}
\label{app:replay-cost}
\leavevmode We use one fixed trained 8B checkpoint and the first training article, with prompt prefixes of 512 and 4,096 tokens. Generation lengths are 128, 256, and 512 tokens, with 32-token blocks and a prompt-refresh interval of 128 tokens. For each configuration, both methods use identical saved token states, transfer decisions, attention selections, and selected boundary/first-active losses. Discrete choices are held fixed. The reference reconstructs the complete recorded history through the selected probes with layerwise activation checkpointing; selective replay starts at the latest prompt refresh and rebuilds the necessary cache dependencies. The reference releases obsolete graph dependencies at full prompt refreshes.

Measurements use one H100 GPU, one untimed warmup, and three timed repetitions, each starting from identical adapter parameters and an empty AdamW state. Update time includes reconstruction, dense-teacher evaluation, backward computation, gradient clipping, and AdamW; shared trajectory collection and raw-gradient export are excluded. We report mean update time and maximum peak allocated GPU memory across repetitions, including model weights. The 14 configurations feasible for both methods yield 42 paired gradient comparisons, all with zero maximum absolute and relative L2 difference and cosine similarity one.

\begingroup

\begin{table}[H]
\centering\small
\setlength{\tabcolsep}{4pt}
\renewcommand{\arraystretch}{1.02}

\caption{\textbf{Selective replay versus checkpointed full-history reconstruction.} Prompt, generation, and probe positions are in tokens; probe positions are zero-based block starts. Full denotes full-history reconstruction. OOM denotes GPU memory exhaustion.}
\label{tab:replay-cost}
\begin{tabular*}{\linewidth}{@{\extracolsep{\fill}}rrrrrrr@{}}
\toprule
 Prompt & Generation & Probe & \multicolumn{2}{c}{Update time (s)} & \multicolumn{2}{c}{Peak memory (GiB)}\\
\cmidrule(lr){4-5}\cmidrule(lr){6-7}
 & & & Full & Selective & Full & Selective\\
\midrule
512 & 128 & 0 & 3.29 & 3.27 & 16.42 & 16.42 \\
512 & 128 & 64 & 29.03 & 3.67 & 36.01 & 16.77 \\
512 & 128 & 96 & 41.74 & 3.66 & 45.64 & 16.77 \\
\midrule
512 & 256 & 0 & 3.32 & 3.32 & 16.67 & 16.67 \\
512 & 256 & 96 & 42.29 & 3.69 & 51.68 & 17.11 \\
512 & 256 & 128 & 19.04 & 3.34 & 53.33 & 16.67 \\
512 & 256 & 224 & 22.32 & 3.71 & 53.33 & 17.11 \\
\midrule
512 & 512 & 0 & 3.34 & 3.33 & 17.27 & 17.27 \\
512 & 512 & 96 & 42.58 & 3.73 & 64.34 & 17.90 \\
512 & 512 & 256 & 25.34 & 3.36 & 77.14 & 17.27 \\
512 & 512 & 480 & 34.67 & 3.73 & 77.14 & 17.90 \\
\midrule
4,096 & 128 & 0 & 4.76 & 4.76 & 27.69 & 27.69 \\
4,096 & 128 & 64 & \textsc{OOM} & 5.16 & \textsc{OOM} & 29.79 \\
4,096 & 128 & 96 & \textsc{OOM} & 5.14 & \textsc{OOM} & 29.79 \\
\midrule
4,096 & 256 & 0 & 4.86 & 4.86 & 28.19 & 28.19 \\
4,096 & 256 & 96 & \textsc{OOM} & 5.24 & \textsc{OOM} & 30.37 \\
4,096 & 256 & 128 & \textsc{OOM} & 4.88 & \textsc{OOM} & 28.19 \\
4,096 & 256 & 224 & \textsc{OOM} & 5.27 & \textsc{OOM} & 30.37 \\
\midrule
4,096 & 512 & 0 & 5.30 & 5.30 & 29.27 & 29.27 \\
4,096 & 512 & 96 & \textsc{OOM} & 5.80 & \textsc{OOM} & 31.65 \\
4,096 & 512 & 256 & \textsc{OOM} & 5.29 & \textsc{OOM} & 29.27 \\
4,096 & 512 & 480 & \textsc{OOM} & 5.74 & \textsc{OOM} & 31.65 \\
\bottomrule
\end{tabular*}
\end{table}
\endgroup

\leavevmode Selective replay fits in GPU memory for all 22 configurations. At 4,096 prompt tokens, the reference exceeds GPU memory in eight later-position configurations, potentially during reconstruction of an earlier prefix before the selected probe. Prompt refreshes release earlier dependencies, so memory usage also depends on position within the refresh interval.
\endgroup

\FloatBarrier
\subsection{Same-budget dense-student comparison}
\label{app:dense-student-control}
\leavevmode \tabref{tab:dense-student} reports the dense student under fresh dense and \textsc{Reprise} inference, together with \textsc{Reprise}-trained checkpoints under the same cached policy. The runs share 64 training articles, data order, rank eight, seeds, 64 updates, probe-selection rules, and AdamW hyperparameters. Each dense student collects its own fresh dense trajectory and uses the frozen teacher at the same saved states. The matched budget is the number of parameter updates; measured training times are 70.51, 71.79, and 71.22 minutes for Seed~1, Seed~2, and Seed~3.

\leavevmode Teacher and dense student have identical initial weights, and the adapter up-projections start at zero. All three first-step losses are recorded as zero, with gradient norms of approximately $2.5\times10^{-7}$. Finite-precision gradients and AdamW updates move the students from this initial point; final KL losses are 0.00152, 0.00144, and 0.00197. These measurements characterize identical-initialization self-distillation and its transfer to the cached policy. Under \textsc{Reprise} inference, the paired gains of \textsc{Reprise} training over the dense control are 11.03 and 2.32 points, with 95\% confidence intervals of [3.03, 18.93] and [0.33, 4.35].

\section{Baseline implementations and ablation protocols}
\label{app:baselines}
\begin{table}[h]
\centering\small
\caption{Baseline implementations and configurations.}
\begin{tabularx}{\linewidth}{l>{\raggedright\arraybackslash}X}
\toprule
Baseline & Repository, revision, and configuration\\
\midrule
SparseD & \url{https://github.com/INV-WZQ/SparseD}\newline
Revision \texttt{52155b4aa78368695f96744cade06d2e0865d085}\newline
skip=.2, select=.3, block size=128, total steps=$G$\\
dLLM-Cache & \url{https://github.com/maomaocun/dLLM-cache}\newline
Revision \texttt{17235bffc8c5b587a2dc6f7dc76fcd01eab76e3a}\newline
prompt interval=100, generation interval=7, transfer ratio=.25\\
\bottomrule
\end{tabularx}
\end{table}

\leavevmode \textbf{Prefilling-dLLM.} We use \url{https://github.com/menik1126/Prefilling-dLLM}, revision \texttt{7ae0c9272bce3564acc3ab69ed72d099eb5631d0}, with 1,024-token chunks, top-$K=2$, up to 64 query tokens for self-information scoring, full bidirectional score masking, and zero token-eviction capacity. All 32 layers use external FlashAttention. RULER and V1 use threshold 0.9 and their matched generation budgets; V2 uses the shared four-token FP16 protocol. Prompt scoring, selection, cache construction, and generation are included in synchronized request latency. One exact-input warmup precedes one measured generation per method/input. \appref{app:prefilling-scoring-work} gives the scoring-call analysis.

\leavevmode \textbf{Focus-dLLM.} We use \url{https://github.com/Longxmas/Focus-dLLM}, revision \texttt{3e446a3c17351619de5e4bca0f1227372570e27f}. Its LLaDA policy uses window size 8, sparse ratio 0.5, prediction factor 4, attention-sink fraction 0.01, and skip layer 6. RULER/V1 use BF16, 32-position blocks, and one committed token per forward through the task budget; V2 uses FP16 and $G=B=\mathrm{steps}=4$. Table~\ref{tab:parallel-quality-speed} uses the official fused path, enabled by \texttt{USE\_FUSED\_ATTN=1}, which calls \texttt{sgl\_kernel.flash\_attn.flash\_attn\_with\_kvcache} from sgl-kernel 0.4.1. Each method--input pair is evaluated in three separate repetitions, each preceded by an exact-input warmup. Synchronized request latency includes cache construction and attention selection; it excludes model loading, weight switching, warmup, text decoding, and scoring. The public SDPA path supplies the shared-backend control. Paired results and complete backend comparisons are in \appref{app:table2-paired} and \appref{app:focus-backends}.

\textbf{SparseD.} The implementation recomputes Q/K/V projections and MLPs for every prompt and generation row at each forward pass and reuses the attention pattern after the dense phase. This phase covers steps $0$ through $\lfloor .2G\rfloor+1$, with pattern construction at the final step. Subsequent passes apply the per-head pattern through FlexAttention. Each selection retains $\max(1,\lfloor .3n_k\rfloor+1)$ of $n_k$ key blocks, with a separate selection over the suffix. Rounding and suffix selection determine the resulting graph density. We retain the authors' attention and selection code and adapt the sampler and vocabulary-head range.

\textbf{dLLM-Cache.} The original implementation refreshes all layer-zero rows at each forward pass. Deeper layers refresh prompt rows at $t\bmod100=0$ and generation rows at $t\bmod7=0$, with zero-based $t$. Between generation refreshes, the $G/4$ positions with lowest cosine similarity between current and cached values are selected from the entire generation canvas, including filled and future masked positions. All generation values are recomputed; queries, keys, attention outputs, and MLP outputs update only at selected generation rows. Remaining keys and attention/MLP outputs are reused. The .25 parameter sets the fraction of generation positions selected for these updates. Attention remains dense; the sampler and vocabulary-head range are adapted.

\textbf{Shared evaluation settings.} Untrained methods share pretrained weights, BF16 precision, inputs, output budgets, forward counts, token-transfer rules, and timing boundaries. Trained variants share the deployment policy. Methods are paired by input and physical GPU in the RULER 64K and eight-task LongBench ablations, with requests run serially.

\textbf{Execution order.} The RULER 64K ablation alternates REPRISE and detached prompt-cache models by ascending training seed, followed by untrained sparse and dense cached models. The three GPU slots rotate this fixed list by zero, two, and four entries. Fresh sparse distillation models are evaluated in a separate runtime batch on the same GPUs.

\textbf{Runtime differences.} All methods use a common sampler with their respective numerical backends. Kernels, sparsity, refresh policies, layer-zero treatment, and reused states differ across systems. External baselines use pretrained weights. The 32K evaluations span separate runtime batches, and the fresh sparse distillation runs use a different source-to-GPU assignment from the cached-training runs. Cross-system latency ratios reflect both the algorithms and their implementations.

\textbf{Context lengths.} RULER inputs are constructed with task-specific output reserves. The 64K ablation set has at most 65,453 prompt tokens and 65,709 total positions with the 256-position generation canvas. The additional seed-42 evaluation reaches 65,720 total positions. We retain the generated prompts without truncating them to a 65,536-position total.

\FloatBarrier
\subsection{Evaluation protocol}
\textbf{Ablation datasets.} RULER training ablations use 32 inputs from each of 13 tasks, giving 416 inputs at each of 32K and 64K \citep{hsieh2024ruler}. The 64K ablation inputs use generation seed 2026091801. An additional 64K evaluation uses seed 42 and is reported separately in \appref{app:results}. The two 64K sets have no identical prompt-token hashes and can share underlying QA corpora. Every RULER ablation request uses $G=\mathrm{NFE}=256$. The LongBench ablation subset contains eight English tasks with 32 inputs each \citep{bai2024longbench}. It uses official prompts, output budgets, and scorers, with an equal-task mean over this subset. The longest prompt has 39,607 tokens under a 40,015-token selection cap. Requests execute the full generation budget; EOS truncation is applied only for scoring.

\section{Complete seed and task results}
\label{app:results}
\begin{table}[!ht]
\centering
\small
\setlength{\tabcolsep}{8pt}
\renewcommand{\arraystretch}{1.12}
\caption{\textbf{Training ablations on RULER.} Equal-task scores on 416 inputs per length under the same deployed sparse/cache policy. Trained entries report the mean $\pm$ sample SD across three seeds.}
\label{tab:training-ablation}
\begin{tabular*}{\linewidth}{@{\extracolsep{\fill}}lrr@{}}
\toprule
\rowcolor{TableHeader}
Training & RULER 32K & RULER 64K\\
\midrule
Untrained sparse & 72.27 & 73.49\\
Fresh sparse KD & \scorestd{77.05}{1.05} & \scorestd{78.24}{0.54}\\
Detached prompt cache & \scorestd{74.99}{2.98} & \scorestd{76.67}{1.50}\\
\rowcolor{RepriseTint}
REPRISE & \scorestd{\best{80.56}}{1.33} & \scorestd{\best{79.62}}{1.02}\\
\bottomrule
\end{tabular*}
\end{table}

\begin{table}[!ht]
\centering
\fontsize{10}{12}\selectfont
\setlength{\tabcolsep}{3pt}
\renewcommand{\arraystretch}{1.10}
\caption{\textbf{Per-task RULER 64K training ablations.} Scores average 32 inputs per task and three training seeds. Differences are REPRISE minus each control, computed before rounding; best mean scores are bold.}
\label{tab:new64tasks}
\begin{tabularx}{\linewidth}{@{}l*{5}{>{\raggedleft\arraybackslash}X}@{}}
\toprule
\rowcolor{TableHeader}
Task & REPRISE & Detached & Fresh sparse & $\Delta$ detached & $\Delta$ fresh\\
\midrule
Common words & \best{0.00} & \best{0.00} & \best{0.00} & 0.00 & 0.00\\
Frequent words & 60.07 & 58.68 & \best{60.42} & 1.39 & $-0.35$\\
Multiple keys 1 & \best{100.00} & \best{100.00} & \best{100.00} & 0.00 & 0.00\\
Multiple keys 2 & \best{100.00} & \best{100.00} & \best{100.00} & 0.00 & 0.00\\
Multiple keys 3 & \best{100.00} & \best{100.00} & \best{100.00} & 0.00 & 0.00\\
Multiple queries & \best{97.14} & 92.71 & 95.57 & 4.43 & 1.56\\
Multiple values & \best{58.07} & 50.52 & 56.77 & 7.55 & 1.30\\
Single needle 1 & \best{100.00} & \best{100.00} & \best{100.00} & 0.00 & 0.00\\
Single needle 2 & \best{100.00} & \best{100.00} & \best{100.00} & 0.00 & 0.00\\
Single needle 3 & \best{100.00} & 97.92 & 97.92 & 2.08 & 2.08\\
QA 1 & \best{80.21} & 66.67 & 71.88 & 13.54 & 8.33\\
QA 2 & \best{44.79} & 36.46 & 41.67 & 8.33 & 3.13\\
Variable tracking & \best{94.79} & 93.75 & 92.92 & 1.04 & 1.88\\
\midrule
\rowcolor{RepriseTint}
Equal-task mean & \best{79.62} & 76.67 & 78.24 & 2.95 & 1.38\\
\bottomrule
\end{tabularx}
\end{table}

Task-level effects vary in sign and magnitude (\tabref{tab:new64tasks}). Against fresh sparse distillation on the RULER 64K ablation set, the two QA tasks improve by 8.33 and 3.13 points, while frequent-word extraction changes by $-0.35$. Several retrieval tasks are at ceiling; all trained variants score zero on common-word extraction.

\subsection{RULER 64K training ablations}
\begin{table}[h]
\centering\small
\caption{Training-seed results on the RULER 64K ablation set, with 416 inputs per model. Entries are score / mean request seconds. Differences are computed before rounding.}
\label{tab:new64seeds}
\begin{tabular}{lrrr}
\toprule
Seed & REPRISE & Detached prompt cache & Fresh sparse distillation\\
\midrule
 Seed~1 & 80.2684 / 26.8815 & 76.2019 / 26.8052 & 78.8462 / 26.8301\\
Seed~2 & 80.1522 / 26.8280 & 78.3454 / 26.8400 & 78.0609 / 26.7554\\
Seed~3 & 78.4415 / 26.8124 & 75.4607 / 26.7787 & 77.8165 / 26.9055\\
\midrule
Mean & 79.6207 / 26.8406 & 76.6693 / 26.8079 & 78.2412 / 26.8303\\
\bottomrule
\end{tabular}
\end{table}

REPRISE outperforms both training controls for every seed. The untrained sparse model scores 73.4896 at 26.7319 seconds, and the dense cached model scores 71.3101 at 42.4492 seconds, each on the same 416 inputs.

\begin{figure}[!ht]
\centering
\includegraphics[width=.92\linewidth]{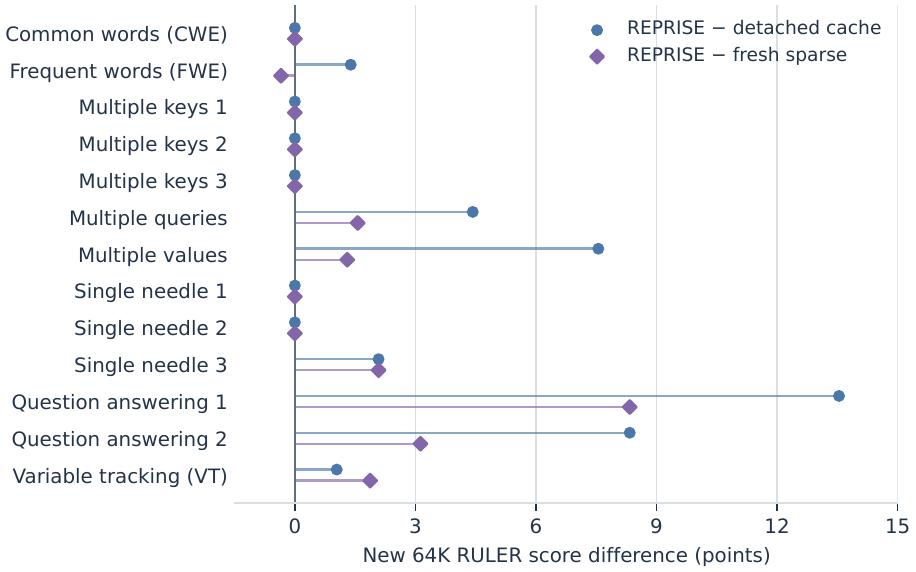}
\caption{Task-level effects of REPRISE on the RULER 64K ablation set. Circles and diamonds show three-seed mean score differences from the two training controls. Each segment connects zero to the point estimate. Task names follow \tabref{tab:new64tasks}.}
\label{fig:task-effects}
\end{figure}
\FloatBarrier
\subsection{RULER 32K and LongBench results}
\begin{table}[!ht]
\centering\small
\setlength{\tabcolsep}{4pt}
\renewcommand{\arraystretch}{1.02}

\caption{Seed results, grouped by benchmark and metric. RULER 32K uses 416 inputs per model; the eight-task LongBench subset uses 256. Fresh sparse distillation scores use the same LongBench inputs (\appref{app:natural-fresh-control}).}
\label{tab:historicalseeds}
\begin{tabular*}{\linewidth}{@{\extracolsep{\fill}}lrrr@{}}
\toprule
 Method & Seed~1 & Seed~2 & Seed~3\\
\midrule
\multicolumn{4}{l}{RULER 32K: score / mean request seconds}\\
REPRISE & 81.23 / 17.22 & 81.42 / 17.10 & 79.03 / 17.10\\
Detached prompt cache & 73.63 / 17.12 & 78.42 / 17.22 & 72.93 / 17.00\\
Fresh sparse & 77.94 / 17.27 & 77.32 / 17.12 & 75.89 / 17.21\\
\midrule
\multicolumn{4}{l}{LongBench subset: score}\\
REPRISE & 40.20 & 40.56 & 40.17\\
Detached prompt cache & 39.81 & 39.59 & 40.40\\
Fresh sparse & 38.57 & 38.60 & 41.07\\
\midrule
\multicolumn{4}{l}{LongBench subset: mean request seconds}\\
REPRISE & 5.96 & 5.93 & 5.95\\
Detached prompt cache & 5.91 & 5.95 & 5.92\\
\bottomrule
\end{tabular*}
\end{table}

\begin{table}[!ht]
\centering\small
\caption{RULER 32K task scores for the gradient comparison, averaged over 32 inputs per task and three training seeds. Differences are REPRISE minus detached cache, computed before rounding.}
\label{tab:ruler32tasks}
\begin{tabular}{lrrr}
\toprule
Task & REPRISE & Detached prompt cache & Difference\\
\midrule
cwe & 4.90 & 2.60 & +2.29\\
fwe & 63.54 & 68.06 & $-4.51$\\
niah\_multikey\_1 & 100.00 & 100.00 & 0.00\\
niah\_multikey\_2 & 100.00 & 100.00 & 0.00\\
niah\_multikey\_3 & 100.00 & 100.00 & 0.00\\
niah\_multiquery & 99.48 & 95.57 & +3.91\\
niah\_multivalue & 71.88 & 49.74 & +22.14\\
niah\_single\_1 & 100.00 & 100.00 & 0.00\\
niah\_single\_2 & 100.00 & 100.00 & 0.00\\
niah\_single\_3 & 90.63 & 72.92 & +17.71\\
qa\_1 & 59.38 & 47.92 & +11.46\\
qa\_2 & 63.54 & 43.75 & +19.79\\
vt & 93.96 & 94.38 & $-0.42$\\
\midrule
Mean & 80.56 & 74.99 & +5.57\\
\bottomrule
\end{tabular}
\end{table}

\begin{table}[!ht]
\centering\small
\caption{Latency comparison on the eight-task LongBench subset. Scores average tasks equally across 256 shared inputs; trained variants average three seeds. Time / ours is the ratio of mean request latencies. The fresh sparse LongBench control appears in \appref{app:natural-fresh-control}.}
\label{tab:longbench}
\begin{tabular}{lrrr}
\toprule
Method & Score $\uparrow$ & Seconds $\downarrow$ & Time / ours\\
\midrule
Fresh dense & 39.49 & 111.79 & 18.80$\times$\\
SparseD adaptation & 39.68 & 107.69 & 18.11$\times$\\
dLLM-Cache adaptation & 39.33 & 15.66 & 2.63$\times$\\
Dense attention, cached & 39.23 & 6.15 & 1.03$\times$\\
Sparse attention, untrained & 39.48 & 5.98 & 1.01$\times$\\
\midrule
Detached prompt cache & 39.93 & 5.93 & 1.00$\times$\\
\rowcolor{RepriseTint}
REPRISE (ours) & 40.31 & 5.95 & 1.00$\times$\\
\bottomrule
\end{tabular}
\end{table}

\FloatBarrier

\FloatBarrier
\subsection{LongBench task-level results}
\begin{table}[!ht]
\centering
\fontsize{10}{12}\selectfont
\setlength{\tabcolsep}{3pt}
\renewcommand{\arraystretch}{1.10}
\caption{\textbf{Task-level quality on the LongBench subset.} All eight tasks, 32 sources each, with official task metrics; best mean scores in bold. Baseline adaptations follow \tabref{tab:ruler}. Untrained uses our sparse/cache policy without adaptation; detached and REPRISE average all three seeds.}
\label{tab:longbenchtasks}
\begin{tabularx}{\linewidth}{@{}l*{5}{>{\raggedleft\arraybackslash}X}@{}}
\toprule
\rowcolor{TableHeader}
Task & SparseD & dLLM-Cache & Untrained & Detached & REPRISE\\
\midrule
Qasper & \best{17.38} & 15.29 & 10.58 & 13.41 & 14.89\\
MultifieldQA & 19.97 & 25.12 & 24.40 & \best{26.64} & 25.58\\
HotpotQA & 14.71 & 17.19 & 21.42 & \best{22.17} & 16.12\\
2WikiMQA & 14.26 & 15.92 & \best{20.23} & 17.46 & 17.32\\
GovReport & \best{31.75} & 29.23 & 22.28 & 25.03 & 25.05\\
TREC & 71.88 & 68.75 & \best{78.13} & 70.83 & 66.67\\
Passage retrieval & \best{98.44} & 95.83 & 91.67 & 90.40 & 96.09\\
RepoBench-P & 49.06 & 47.31 & 47.16 & 53.51 & \best{60.78}\\
\midrule
\rowcolor{RepriseTint}
Mean & 39.68 & 39.33 & 39.48 & 39.93 & \best{40.31}\\
\bottomrule
\end{tabularx}
\end{table}

\leavevmode On the eight-task LongBench subset, REPRISE exceeds detached prompt-cache training by 0.38 points, with a 95\% paired bootstrap confidence interval of [-1.34, 2.06]. One seed has a negative difference.

Task-level changes vary in sign and magnitude (\tabref{tab:longbenchtasks}). Compared with the untrained sparse model, REPRISE gains 13.63 points on RepoBench-P and loses 5.30 points on HotpotQA and 11.46 points on TREC. Prompt lengths and refresh counts for this subset are reported in \appref{app:lbdata}.

\subsection{Additional RULER 64K evaluation}
This additional evaluation uses RULER generation seed 42 and 32 inputs from each of the same 13 tasks. REPRISE scores 78.4108 at 27.1234 seconds, the detached prompt-cache model scores 76.1779 at 27.0774 seconds, the untrained sparse model scores 73.3494 at 27.0520 seconds, and the dense cached model scores 70.5208 at 42.8684 seconds. REPRISE exceeds detached prompt-cache training by 2.2329 points, with a 95\% paired bootstrap confidence interval of [0.9842, 3.4522] and a negative difference for one seed. These inputs are separate from the seed-2026091801 ablation set.

\FloatBarrier
\section{Statistics, timing, and implementation checks}
The statistical procedures and request-level timing below apply to the RULER training ablations and the eight-task LongBench subset. Protocols for the main benchmark comparison are given in \appref{app:cache-comparison} and \appref{app:ruler-matched}.
\label{app:statistics}
\textbf{RULER input construction.} Inputs use OpenCompass 0.4.2 generators with Wonderwords 2.2.0. The 32K ablation set and additional 64K evaluation use generation seed 42; the 64K ablation set uses seed 2026091801. Prompts are encoded without added special tokens or a chat wrapper. The generator reserves 128 tokens for needle tasks, 30 for variable tracking, 120 for common-word extraction, and 50 for frequent-word extraction and QA. The frequent-word generator receives the target length minus its 50-token reserve. Each prompt and its task-specific reserve must fit within the target length. Evaluation uses a fixed generation budget of $G=256$.

\textbf{Task scores.} RULER uses case-insensitive substring matching. QA scores whether any reference answer occurs; other tasks score the fraction of reference strings found within the prediction. LongBench uses QA F1 for its four QA tasks, ROUGE-L for GovReport, and the official classification, retrieval, and code-similarity metrics for the remaining tasks, taking the maximum over reference answers. TREC strips leading newlines and retains the first prediction line before scoring. For both benchmarks, we average unrounded example scores within each task, scale task means to 0--100, and weight tasks equally.

\subsection{Paired source bootstrap}
For task $k$, source $i$, seed $s$, and score $Y_{kis}$, the training contrast is
\begin{equation}
d_{ki}=\frac13\sum_{s=1}^3\left(Y^{\mathrm{ours}}_{kis}-Y^{\mathrm{control}}_{kis}\right),
\qquad \widehat\Delta=\frac1K\sum_{k=1}^K\frac1{n_k}\sum_{i=1}^{n_k}d_{ki}.
\end{equation}
Each bootstrap replicate samples $n_k$ example IDs with replacement independently within each task and recomputes the equal-task mean. All methods and training seeds for a sampled example remain paired. The interval is the 2.5th--97.5th percentile of 10,000 means. The registered benchmark example is the resampling unit, with its three seeds grouped together. The bootstrap treats distinct example IDs as independent, including IDs that share underlying documents.

For the RULER 64K ablation, bootstrap sampling uses random seed 2026091801 for REPRISE minus detached prompt-cache training and 2026091802 for REPRISE minus fresh sparse distillation. Both contrasts and the fitted models were specified before scoring. The reported 95\% intervals are unadjusted and conditional on the three fitted model pairs and benchmark corpora.

\leavevmode On the eight-task LongBench subset, REPRISE exceeds SparseD by 0.63 points, with a 95\% paired bootstrap confidence interval of approximately [$-1.63$, 2.92], and dLLM-Cache by 0.98 points, with an interval of [$-1.08$, 3.08].

\subsection{Request-latency measurement}
This protocol covers the BF16 ablation and additional-baseline evaluations and the 26-input repeated timing experiment. Full-request retrieval timings use the separate protocol in \appref{app:phase-timing} and average the paired latency ratios for individual inputs.
Latency is synchronized wall-clock time, including harness overhead, for one pretokenized request with model weights already on the GPU. The timer starts before prompt transfer and inference-wrapper construction and ends after copying output IDs and decoding the prefix before EOS. It includes prefill, KV allocation, selection/planning, refreshes, generation, per-step runtime checks, and any first-use kernel compilation. Prompt rendering/tokenization, model loading, pre-run validation, adapter folding, scoring, file writes, and post-request cleanup are excluded.

Each request starts with empty KV and sparse-pattern state. A synthetic warm-up with 512 prompt tokens and 32 generation positions precedes evaluation; compiled kernels may persist afterward. All measured dataset requests are included in the configuration mean. Speedup is the ratio of mean request latencies. Requests run serially on one GPU.

For the repeated timing experiment in \appref{app:timing}, configurations run in the order dense $H=32$, dense $H=64$, sparse $H=64$, then the three trained REPRISE models at $H=128$, cyclically shifted by GPU slot. The $H=64$ pair compares attention policies at the same refresh interval. The REPRISE configurations change both trained weights and the refresh interval.

\subsection{Evaluation and implementation validation}
Official scores are independently recomputed from saved predictions. Validation checks input coverage and identities, prompt hashes, generation traces, numerical settings, and checkpoint identities. Optimizer and replay checks are described in \appref{app:training}.

\section{Proof and interpretation of the local bound}
\label{app:proofs}
\begin{proposition}
\label{prop:bound}
Fix a query $q\in\R^d$, finite fresh keys $k_j$, values satisfying $\|v_j\|_2\le R$, and a nonempty retained set $S$. Let $a_D$ be fresh dense attention, and $a_{ST}$ attention restricted to $S$ with stale keys and values. Suppose the fresh dense probability mass outside $S$ is $\epsilon$, and retained key and value perturbations are bounded by $\delta_K$ and $\delta_V$ in Euclidean norm. Then
\begin{equation}
\|a_D-a_{ST}\|_2\le2R\epsilon+\frac{2R\|q\|_2\delta_K}{\sqrt d}+\delta_V.
\label{eq:bound}
\end{equation}
\end{proposition}
The bound separates local attention error into omitted-mass and state-perturbation terms for a fixed query and retained set in exact arithmetic.

\subsection{Proof of Proposition~\ref{prop:bound}}
Let $p=\softmax(qK^\top/\sqrt d)$ and let $p_S$ be its conditional distribution on $S$. Finite logits and a nonempty retained set imply $1-\epsilon>0$. If $\epsilon>0$, write
\begin{equation}
a_D=(1-\epsilon)a_S+\epsilon a_{\mathrm{out}}.
\end{equation}
Both $a_S$ and $a_{\mathrm{out}}$ are convex combinations of fresh values with norms at most $R$. Thus $\|a_D-a_S\|_2\le2R\epsilon$. The same conclusion holds when $\epsilon=0$.

For finite logit vectors $z,z'$ and $h=z'-z$, define $r(t)=\softmax(z+th)$. The softmax derivative gives
\begin{equation}
\sum_j|\dot r_j(t)|
=\sum_j r_j(t)\left|h_j-\sum_l r_l(t)h_l\right|
\le2\|h\|_\infty.
\end{equation}
Integrating over $t\in[0,1]$ yields
\begin{equation}
\|\softmax(z)-\softmax(z')\|_1\le2\|z-z'\|_\infty.
\end{equation}
A retained key perturbation of norm at most $\delta_K$ changes its logit by at most $\alpha=\|q\|_2\delta_K/\sqrt d$. Let $p'_S$ be the conditional attention weights formed from the stale retained keys. Then
\begin{align}
a_S-a_{ST}&=\sum_{j\in S}(p_{S,j}-p'_{S,j})v_j
+\sum_{j\in S}p'_{S,j}(v_j-v'_j),\\
\|a_S-a_{ST}\|_2&\le2R\alpha+\delta_V.
\end{align}
The triangle inequality with the truncation bound proves Eq.~\eqref{eq:bound}.

At a sparse prompt refresh, $\delta_K=\delta_V=0$ relative to dense attention on the same layer inputs. At a subsequent dense generation query, $\epsilon=0$.

\subsection{Selection and token-decision margins}
If every candidate block score changes by at most $e$, a gap greater than $2e$ between the weakest selected and strongest unselected optional block preserves the selected set, provided the budget and mandatory set are fixed. The original score difference can decrease by at most $2e$. Without a positive margin, arbitrarily small score perturbations can change a discrete top-$k$ set.

Similarly, if every vocabulary logit changes by at most $\eta$, an argmax margin greater than $2\eta$ preserves the predicted token at a fixed position. Preserving the transferred position also requires a confidence margin across eligible positions. For one softmax coordinate, the $\ell_1$ norm of its gradient is $2p_j(1-p_j)\le1/2$, so its probability changes by at most $\eta/2$. The maximum token probability obeys the same bound. With a fixed eligible-position set and the logit bound at every position, a confidence gap greater than $\eta$ preserves the winning position. A threshold decision requires distance greater than $\eta/2$ from the threshold. These sufficient conditions assume exact arithmetic.

\subsection{Interaction between sparsity and staleness}
Consider two fresh values $(1,-1)$ with equal attention weights. The dense output is zero. Retaining only the first value gives a sparse output of one. Add a common stale value shift $t$ to both values. The stale dense output is $t$ and the sparse stale output is $1+t$. Relative to the fresh dense output, the squared-error interaction is
\begin{equation}
(1+t)^2-1-t^2=2t.
\end{equation}
It is positive for $t>0$ and negative for $t<0$, so the interaction depends on the stale value shift.

\subsection{Refresh exposure}
\leavevmode Two deterministic executions with identical initial state, weights, graph, arithmetic, transfer rule, and cache updates remain identical until their first differing refresh operation. This follows by induction over the shared operations. The first differing refresh marks the start of exposure to the changed cache policy.

\section{Average gains over dense cached attention}
\label{app:aggregate}
This post-hoc summary compares REPRISE with the untrained dense cached baseline under the same refresh schedule on RULER 32K, the RULER 64K ablation set, and the eight-task LongBench subset (\tabref{tab:ruler}). Let $q_s,q_s^D$ denote their equal-task scores and $t_s,t_s^D$ their mean request latencies in setting $s$. We report
\begin{equation}
\overline{\Delta q}=\frac13\sum_{s=1}^3(q_s-q_s^D),\qquad
\overline r_{\mathrm{geo}}=\exp\!\left(\frac13\sum_{s=1}^3\log\frac{t_s^D}{t_s}\right).
\end{equation}
Each setting receives equal weight, regardless of its input count. Scores are on a 0--100 scale and use the task metrics of each benchmark. The comparison includes changes in attention execution and trained weights.

\begin{table}[h]
\centering\small
\caption{Scores and mean request latencies used to calculate the average gains over dense cached attention. Calculations use unrounded values.}
\label{tab:aggregate}
\begin{tabular}{lrrrr}
\toprule
& \multicolumn{2}{c}{Score} & \multicolumn{2}{c}{Mean seconds}\\
\cmidrule(lr){2-3}\cmidrule(lr){4-5}
Setting & REPRISE & Dense cached & REPRISE & Dense cached\\
\midrule
RULER 32K & 80.56090 & 73.24519 & 17.14135 & 20.87269\\
RULER 64K & 79.62073 & 71.31010 & 26.84062 & 42.44923\\
LongBench subset & 40.31277 & 39.22646 & 5.94540 & 6.14709\\
\bottomrule
\end{tabular}
\end{table}
REPRISE improves scores by 5.57 points on average, with a geometric mean speedup of 1.26$\times$.

\section{Supplementary diagnostics}
\label{app:coverage}
\leavevmode A separate 256-input LongBench subset gave REPRISE and detached prompt-cache scores of 41.72 and 40.22, a difference of 1.50 points with a 95\% paired bootstrap confidence interval of [$-0.17$, 3.12] and a negative difference for one seed. These results are reported separately from \tabref{tab:longbench}. A two-seed, 32-input pilot comparing mixed-age and zero-age training gave stale-NLL differences of +0.005580 and $-0.004326$ nats. Their mean is +0.000627, with an interval of [$-0.006735$, 0.008954].

FP8 KV pilot evaluations use different protocols and are excluded from the BF16 ablation tables. The 128K-cap LongBench results in \tabref{tab:cache-quality} follow \appref{app:cache-comparison}. The adopted memory-release implementation preserves MLP row shapes and is checked against the preceding inference implementation. Synthetic cases use $P\in\{512,4096,32768\}$ and $G=160$. They require logit agreement within absolute and relative tolerance 0.005, identical token argmax and transfer positions on every forward, matching cache-update events, and KV agreement at four selected forwards. A separate $(P,G)=(65536,256)$ case checks memory capacity and refresh counts. The dense cached variant uses the same checks with all prompt blocks retained.

Fresh sparse LongBench results appear in \appref{app:natural-fresh-control}.

\FloatBarrier
\section{Eight-task LongBench subset and workload}
\label{app:lbdata}
We use \texttt{THUDM/LongBench} at the following revisions. Code supplies templates, output budgets, and metrics; data supplies the source archive.
\begin{center}
\begin{tabular}{ll}
Code (GitHub) & \texttt{2e00731f8d0bff23dc4325161044d0ed8af94c1e}\\
Data (Hugging Face) & \texttt{5e628be450b7e67fb7ae6e201bd6d8f7056f7672}
\end{tabular}
\end{center}

The subset uses the eight tasks' official LongBench-E \texttt{\_e.jsonl} source members. Before selection, we excluded 485 task--example IDs from existing reference, training, and development sets. Underlying text can overlap across distinct IDs. Eight additional candidates exceeded the 40,015-token prompt cap. Prompts use the official templates and model tokenizer with \texttt{add\_special\_tokens=True} and no truncation.

Strata are defined by the raw dataset's \texttt{length} field, with boundaries at 4,000 and 8,000. Model-token counts are recorded separately as prompt lengths. Each task initially targets 11, 11, and 10 examples across the three bins, capped by availability after exclusions. A deficit is filled one example at a time from the eligible bin with the smallest current quota, breaking ties in ascending bin order. Candidates within a bin are ordered by the hexadecimal SHA256 of the UTF-8 string formed by joining \texttt{overnight-independent-20260916}, \texttt{longbench}, the task name, and the raw example ID with colons. We take the first candidates up to each quota.

\begin{table}[h]
\centering\small
\caption{Eight-task LongBench subset, 32 examples per task. Bins list counts for raw lengths $<4{,}000$, $[4{,}000,8{,}000)$, and $\ge8{,}000$. $P$ lists minimum / median / maximum model prompt tokens. $G=\mathrm{NFE}$ is the fixed official task budget, $F=\lceil G/128\rceil$ counts full prompt refreshes including initialization, and $D$ counts prompts using the dense fallback because $P<4096$.}
\label{tab:lbworkload}
\begin{tabular}{lrrrrr}
\toprule
Task & Bins & $P$ min / median / max & $G$ & $F$ & $D$\\
\midrule
qasper & 13 / 13 / 6 & 3511 / 5973 / 21921 & 128 & 1 & 3\\
multifieldqa\_en & 16 / 16 / 0 & 1285 / 6102.5 / 10859 & 64 & 1 & 7\\
hotpotqa & 11 / 11 / 10 & 838 / 10228.5 / 17228 & 32 & 1 & 6\\
2wikimqa & 11 / 11 / 10 & 2446 / 7299.5 / 16571 & 32 & 1 & 3\\
gov\_report & 11 / 11 / 10 & 2205 / 7146.5 / 18263 & 512 & 4 & 9\\
trec & 11 / 11 / 10 & 1132 / 8250.5 / 18146 & 64 & 1 & 6\\
passage\_retrieval\_en & 11 / 11 / 10 & 3615 / 7755.5 / 13683 & 32 & 1 & 3\\
repobench-p & 11 / 11 / 10 & 3708 / 16926 / 39607 & 64 & 1 & 2\\
\bottomrule
\end{tabular}
\end{table}

\leavevmode The resulting raw-bin counts are 95, 95, and 66. Across all 256 prompts, the median native length is 7,505 and 39 use the dense fallback. The accompanying \texttt{REPRISE\_reproducibility.zip} contains the exact registry in \texttt{lb256\_ablation.json}, the 485 protected IDs and eight capacity exclusions in \texttt{longbench256\_exclusions.json}, dataset revisions, prompt-token hashes, and a verification script. It also includes the separate baseline-comparison subset and the primary benchmark manifests.

Seven tasks, covering 224 examples, have $G\le128$ and no second full prompt refresh. Only GovReport, with $G=512$, reaches four full refreshes. A one-refresh request reuses the initial prompt KV on subsequent forwards and can expose errors in that representation. Schedule comparisons require requests long enough to reach a differing refresh boundary.

\section{Fresh KV stability diagnostic}
\label{app:kv-stability}
We measure KV stability using the unadapted UltraLLaDA model in BF16 on one A800 GPU. The first two training articles each provide 4,096 prompt tokens and 128 initially masked generation positions. Each trajectory contains 128 forward passes, each filling the highest-confidence masked position in the current 32-position block.

Each forward recomputes the full sequence through all 32 layers with dense attention and freshly computed KV. We capture native post-RoPE K and V at layers 8, 16, 24, and 32, sampling 128 evenly spaced prompt positions and all 128 generation positions. The heads are concatenated at each position. For $Z\in\{K,V\}$, the relative change at position $i$ is
\begin{equation}
d_t^Z(i)=\frac{\lVert Z_t(i)-Z_{t-1}(i)\rVert_2}{\lVert Z_{t-1}(i)\rVert_2}.
\end{equation}
All denominators are nonzero. For each region, we compute the ratios in FP64 and report their mean over sampled positions. Each plotted point averages four sampled layers, 16 adjacent transitions, and two inputs with equal weights, with K and V reported separately. Table~\ref{tab:kv-stability} reports each source over its full trajectory.

\begin{table}[!ht]
\centering\small
\caption{Mean adjacent-state KV change (\%) in the fresh dense diagnostic. Unchanged generation excludes the one token directly filled in each transition.}
\label{tab:kv-stability}
\begin{tabular}{llrr}
\toprule
Source & Region & K change & V change\\
\midrule
TRAIN 000 & Prompt & 3.798 & 6.401\\
TRAIN 000 & Generation & 8.527 & 16.978\\
TRAIN 000 & Unchanged generation & 8.215 & 16.366\\
TRAIN 001 & Prompt & 3.658 & 6.126\\
TRAIN 001 & Generation & 8.786 & 17.315\\
TRAIN 001 & Unchanged generation & 8.485 & 16.730\\
\bottomrule
\end{tabular}
\end{table}

At each input's initial state, measured logits and sampled KV are bitwise identical to the fresh dense reference.

The two input trajectories are the experimental units, with dependent token and transition observations within each trajectory. The measurements compare prompt and generation state stability on these sampled training inputs.

\newpage
\subsection{\texorpdfstring{Pre-adaptation prediction and training-cost diagnostics}{Pre-adaptation prediction and training-cost diagnostics}}
\label{app:cache-diagnostics}
\textbf{Common setup.} The new diagnostics in \figref{fig:analysis}(c,d) use the pretrained UltraLLaDA backbone with zero-output rank-8 adapters and no parameter updates. Both run on one NVIDIA A100 80GB PCIe using BF16 backbone/KV states and FP32 adapters. The generation region has $G=128$ positions, generation KV is refreshed every $B=32$ filled positions, and the prompt refresh interval is $H=128$. Sparse prompt attention retains a nominal 25\% of 128-token prompt blocks. Each saved trajectory fills exactly one confidence-selected token per forward, with no EOS truncation. The teacher recomputes the current sequence with dense attention.

\leavevmode \textbf{Prediction mismatch.} We use the first eight training articles, each with a 4,096-token prompt. Each article supplies one trajectory collected by the pretrained sparse cached policy. Fresh sparse, dense cached, and sparse cached predictions are evaluated on identical saved token states and active masked positions. Fresh sparse attention recomputes its pooled Q/K selector, whereas cached sparse execution reuses the selector recorded at cache construction. We compute full-vocabulary $\KL(p_{\rm teacher}\Vert p_{\rm student})$ in FP32, averaged over masked positions in the active block, at positions 0, 8, 16, 24, 31, 32, 40, 48, 56, 63, 64, 72, 80, 88, 95, 96, 104, 112, 120, and 127. Curves average articles equally. Pointwise 95\% intervals use 10,000 bootstrap resamples with articles as the resampling units. Across articles and sampled positions, mean KL values are 0.0843, 0.0977, and 0.1790 for fresh sparse, dense cached, and sparse cached execution.

\leavevmode \textbf{Full-history reconstruction.} We use the first article with 2,560- and 4,096-token prompt prefixes. For each target position in $\{0,8,16,24,32,64,96\}$, the reference implementation reconstructs the complete saved prefix with a differentiable cache and layerwise activation checkpointing, evaluates the target loss, and backpropagates. Incoming caches remain differentiable. Successful conditions use one warmup and two timed repetitions. Time includes student reconstruction, loss evaluation, and backward, excluding trajectory collection, the precomputed teacher, and parameter updates. Time curves report the repetition mean, with min/max error bars; memory is the maximum absolute peak allocated across repetitions, including model weights. The allocator is limited to 95\% of reported device capacity (75.2882\,GiB). The first tested failing target is 32 for the 4,096-token prompt and 64 for the 2,560-token prompt; failure can occur while rebuilding an earlier prefix call. Completion times are reported for successful runs. Dashed memory segments extrapolate the slope of the final two successful measurements to the allocator cap; open markers denote these extrapolated intersections.

\section{Comparison with additional baselines}
\label{app:auxiliary}
This comparison uses the same 416-input RULER ablation sets and eight-task, 256-input LongBench subset described in \appref{app:baselines}. Dense cached uses dense attention with the REPRISE refresh schedule. External baselines are implemented within the evaluation harness using the versions and adaptations specified there. The main 104-input comparisons are reported separately in \appref{app:cache-comparison} and \appref{app:ruler-matched}.

\begin{table}[!ht]
\centering
\fontsize{10}{12}\selectfont
\setlength{\tabcolsep}{4pt}
\renewcommand{\arraystretch}{1.08}

\caption{\textbf{Additional baseline comparisons in BF16.} Scores ($\uparrow$) and mean seconds ($\downarrow$) on 416 inputs per RULER setting and the separate 256-input LongBench subset. REPRISE reports mean $\pm$ sample standard deviation across three training seeds; its times are seed means. External baselines are adaptations. Bold marks the best mean score in each setting.}
\label{tab:ruler}
\begin{tabular*}{\linewidth}{@{\extracolsep{\fill}}llrr@{}}
\toprule
\rowcolor{TableHeader}
Benchmark & Method & Score & Seconds\\
\midrule
RULER 32K & SparseD adaptation & \best{83.26} & 1057.43\\
 & dLLM-Cache adaptation & 71.59 & 122.27\\
 & Dense cached & 73.25 & 20.87\\
 & Untrained sparse & 72.27 & 13.61\\
\rowcolor{RepriseTint}
 & REPRISE (ours) & \scorestd{80.56}{1.33} & 17.14\\
\midrule
RULER 64K & Dense cached & 71.31 & 42.45\\
 & Untrained sparse & 73.49 & 26.73\\
\rowcolor{RepriseTint}
 & REPRISE (ours) & \scorestd{\best{79.62}}{1.02} & 26.84\\
\midrule
LongBench 256 & Fresh dense & 39.49 & 111.79\\
 & SparseD adaptation & 39.68 & 107.69\\
 & dLLM-Cache adaptation & 39.33 & 15.66\\
 & Dense cached & 39.23 & 6.15\\
 & Untrained sparse & 39.48 & 5.98\\
\rowcolor{RepriseTint}
 & REPRISE (ours) & \scorestd{\best{40.31}}{0.22} & 5.95\\
\bottomrule
\end{tabular*}
\end{table}

Compared with dense cached attention, REPRISE improves quality in all three settings and achieves latency ratios of 1.22$\times$, 1.58$\times$, and 1.03$\times$ (\tabref{tab:ruler}). On the RULER 64K ablation set, REPRISE scores 79.62 at 26.84 seconds, compared with 71.31 at 42.45 seconds for dense cached attention. Training raises the untrained sparse score by 6.13 points at similar latency. SparseD achieves a higher RULER 32K score than REPRISE, 83.26 versus 80.56.

On the eight-task LongBench subset, REPRISE scores 40.31 and is 18.80$\times$ faster than fresh dense attention and 1.03$\times$ faster than dense cached attention. Its quality differences from SparseD and dLLM-Cache have confidence intervals that include zero. Complete task-level results and training comparisons appear in \appref{app:results}.

The untrained and trained RULER 32K timings were measured in separate runtime batches. Repeated timing within a common experiment is reported in \appref{app:timing}.

\section{Main LongBench comparison}
\label{app:cache-comparison}
\textbf{Inputs and score aggregation.} LongBench V1 and V2 each use 104 fixed inputs at caps of 32,768, 65,536, and 131,072 tokens. V1 includes five inputs from each of 21 tasks except RepoBench-P, which has four, and reports the equal-task mean. V2 reports accuracy over its 104 questions. All methods share the same inputs within each version and cap. REPRISE uses three trained checkpoints; Prefix, Dual, and NoCache use pretrained weights.

\leavevmode \textbf{Input lengths and truncation.} Inputs exceeding a cap retain equal-length token prefixes and suffixes, without padding. The same source examples are used across caps. For V2, truncation is applied to the original prompt before replacing its final answer-format instruction with \texttt{Answer:}; this replacement removes 15 tokens. \tabref{tab:cache-input-lengths} reports the resulting model-token lengths and counts truncated inputs. The longest V1 input has 72,570 tokens. V1 comparisons across caps also change KV precision and FFN chunking at 128K.

\begin{table}[h]
\centering\small
\caption{Prompt lengths for the fixed LongBench sources, with 104 inputs per row. Truncated counts source prompts shortened before answer-format replacement.}
\label{tab:cache-input-lengths}
\begin{tabular}{lrrrr}
\toprule
Version / cap & Minimum & Median & Maximum & Truncated\\
\midrule
V1 / 32K & 1,572 & 9,042.5 & 32,768 & 3\\
V1 / 64K & 1,572 & 9,042.5 & 65,536 & 1\\
V1 / 128K & 1,572 & 9,042.5 & 72,570 & 0\\
V2 / 32K & 11,410 & 32,753 & 32,753 & 82\\
V2 / 64K & 11,410 & 65,521 & 65,521 & 68\\
V2 / 128K & 11,410 & 106,194 & 131,057 & 42\\
\bottomrule
\end{tabular}
\end{table}

\leavevmode \textbf{Execution.} V1 retains task budgets $G=\mathrm{NFE}\in\{32,64,128,512\}$, 32-position blocks, and deterministic one-token transfer through the full budget. Scoring uses the text before the first EOS and the official task-specific metrics. V2 uses the shared \texttt{Answer:} prompt, FP16 computation and KV, temperature zero, and $G=B=\mathrm{NFE}=4$. Each forward commits one highest-confidence token. A common leading-option extractor accepts an initial standalone A/B/C/D, optionally parenthesized or followed by punctuation and option text; it rejects the A in \texttt{Answer:}. The same extractor is applied to every method. V2 therefore evaluates short direct answers within one generation block; RULER and V1 provide the longer-generation cache comparisons. The short-answer decoding path is checked against the native backbone on validation inputs at their full capped lengths.

For V1 at 32K/64K, cached methods use BF16 KV and compute, with an FFN row chunk of $P+G$. At the 128K cap, they store old KV in FP8 e4m3fn, compute in BF16, and use 4,096-row FFN chunks. Fresh current rows bypass quantization. NoCache has no persistent KV and uses BF16 in V1; it also uses 4,096-row chunks at 128K. Our evaluation engine implements Prefix/Dual policies with dense PyTorch SDPA and REPRISE sparse full refreshes with FlashInfer BSR. Prefix/Dual quality runs pair sources and physical GPUs; NoCache and REPRISE use different GPU assignments and execution batches.

\leavevmode \textbf{Scores.} Table~\ref{tab:cache-quality-seeds} reports all three seeds. On V1, \textsc{Reprise} has a higher mean than Prefix and Dual at every cap; individual seeds show both gains and regressions. Its means are 1.17, 1.14, and 0.41 points below NoCache. On V2, mean accuracy is higher than NoCache at all caps, higher than Prefix/Dual at 32K and 64K, and 0.64 points lower at 128K. The V1 Prefix-to-NoCache gap recovery at 128K is 83.04\%, calculated as $(q_{\mathrm{ours}}-q_{\mathrm{cache}})/(q_{\mathrm{NoCache}}-q_{\mathrm{cache}})$.

\begin{table}[h]
\centering\small
\caption{REPRISE scores for all three checkpoint seeds on the same 104 inputs per setting. SD is computed as the sample standard deviation of the three seed scores.}
\label{tab:cache-quality-seeds}
\begin{tabular}{lrrrr}
\toprule
Version / cap & Seed~1 & Seed~2 & Seed~3 & Mean $\pm$ SD\\
\midrule
V1 / 32K & 38.4765 & 39.1640 & 37.3130 & $38.318 \pm 0.936$\\
V1 / 64K & 38.4765 & 39.3105 & 37.3414 & $38.376 \pm 0.988$\\
V1 / 128K & 39.5065 & 39.2930 & 37.8929 & $38.897 \pm 0.877$\\
V2 / 32K & 33.6538 & 34.6154 & 35.5769 & $34.615 \pm 0.962$\\
V2 / 64K & 35.5769 & 37.5000 & 34.6154 & $35.897 \pm 1.469$\\
V2 / 128K & 35.5769 & 35.5769 & 33.6538 & $34.936 \pm 1.110$\\
\bottomrule
\end{tabular}
\end{table}

\subsection{Sampling uncertainty on the primary V1 subset}
\label{app:v1-uncertainty}
The standard deviations in \tabref{tab:cache-quality} summarize variation across three training seeds. To estimate test-set sampling uncertainty, we average the three REPRISE scores for each source and pair this value with each baseline. We then resample sources within each of the 21 tasks over 10,000 bootstrap draws and weight task means equally. The resulting intervals describe source variation conditional on the selected tasks and three fitted checkpoints.

\leavevmode Table~\ref{tab:v1-paired-uncertainty} reports the nine paired score differences and their 95\% confidence intervals.

\begin{table}[!ht]
\centering\small
\caption{LongBench V1 source-paired score differences. Pointwise percentile intervals use 10,000 bootstrap resamples within each task and an equal-task mean, conditional on the selected subset and three fitted REPRISE checkpoints.}
\label{tab:v1-paired-uncertainty}
\begin{tabular}{llrr}
\toprule
Input cap & Baseline & REPRISE $-$ baseline & 95\% CI\\
\midrule
32K & NoCache & -1.17 & [-3.96, 1.60]\\
32K & Prefix & +0.57 & [-1.57, 2.87]\\
32K & Dual & +0.76 & [-1.34, 3.06]\\
64K & NoCache & -1.14 & [-3.89, 1.63]\\
64K & Prefix & +0.70 & [-1.40, 3.04]\\
64K & Dual & +0.87 & [-1.19, 3.19]\\
128K & NoCache & -0.41 & [-3.39, 2.66]\\
128K & Prefix & +2.01 & [-0.43, 4.78]\\
128K & Dual & +1.61 & [-0.83, 4.39]\\
\bottomrule
\end{tabular}
\end{table}

The eight-task LongBench ablation uses a separate 256-input subset described in \appref{app:lbdata}.

\FloatBarrier
\section{Main RULER comparison}
\label{app:ruler-matched}
\textbf{Inputs and score aggregation.} We use 104 inputs at each target length, with eight from each of 13 RULER tasks. Prefix, Dual, and all three REPRISE checkpoints share the same inputs, generated with seed 42 without truncation or padding. Scores average example scores within each task, then average the 13 tasks equally. The training ablations use 416 inputs per length, with a different 64K input set (\appref{app:baselines}).

Every request uses one 256-position generation canvas, 32-position blocks, and 256 forwards. Each forward fills the highest-confidence masked position in the active block. All forwards are computed, including those after EOS; scoring uses text before the first EOS. Prefix and Dual refresh at block boundaries. Within a block, Prefix updates the active and future suffix, while Dual updates the active block. REPRISE uses its fixed sparse policy and refresh schedule. All three trained checkpoints are retained without length-specific selection.

KV precision and numerical backends follow the settings in \appref{app:cache-comparison}. Prefix and Dual use pretrained weights, and REPRISE uses the same merged checkpoints as the LongBench comparison.

\textbf{Evaluation.} Prefix and Dual are paired by input and physical GPU, with method order alternating by input index. At 32K/64K, scores are recomputed on the designated 104 inputs from the 416-input evaluations. Quality-run times include diagnostic checks and are excluded from latency comparisons.

\begin{table}[h]
\centering\small
\caption{Matched RULER scores, retaining all three checkpoints. SD is the sample standard deviation of the three trained-seed scores on the fixed input set.}
\label{tab:ruler-matched-seeds}
\begin{tabular*}{\linewidth}{@{\extracolsep{\fill}}lrrrrrr@{}}
\toprule
Length & Prefix & Dual & Seed~1 & Seed~2 & Seed~3 & Mean $\pm$ SD\\
\midrule
32K & 69.7917 & 73.1731 & 79.9840 & 79.0865 & 77.1154 & $78.729 \pm 1.467$\\
64K & 68.1571 & 73.4455 & 80.6090 & 79.6474 & 80.7532 & $80.337 \pm 0.601$\\
128K & 49.5513 & 48.3654 & 67.4679 & 68.0929 & 67.5321 & $67.698 \pm 0.344$\\
\bottomrule
\end{tabular*}
\end{table}

\begin{table}[h]
\centering\footnotesize
\setlength{\tabcolsep}{3pt}
\caption{Per-task RULER scores on eight shared inputs per task and length. REPRISE averages all three checkpoints.}
\label{tab:ruler-matched-tasks}
\begin{tabular*}{\linewidth}{@{\extracolsep{\fill}}lrrrrrrrrr@{}}
\toprule
& \multicolumn{3}{c}{32K} & \multicolumn{3}{c}{64K} & \multicolumn{3}{c}{128K}\\
\cmidrule(lr){2-4}\cmidrule(lr){5-7}\cmidrule(lr){8-10}
Task & Prefix & Dual & Ours & Prefix & Dual & Ours & Prefix & Dual & Ours\\
\midrule
cwe & 8.75 & 7.50 & 5.83 & 12.50 & 12.50 & 8.33 & 0.00 & 0.00 & 0.00\\
fwe & 54.17 & 62.50 & 51.39 & 41.67 & 41.67 & 66.67 & 16.67 & 25.00 & 19.44\\
niah\_multikey\_1 & 100.00 & 100.00 & 100.00 & 100.00 & 100.00 & 100.00 & 75.00 & 75.00 & 95.83\\
niah\_multikey\_2 & 100.00 & 100.00 & 100.00 & 100.00 & 100.00 & 100.00 & 87.50 & 75.00 & 100.00\\
niah\_multikey\_3 & 100.00 & 100.00 & 100.00 & 100.00 & 100.00 & 100.00 & 75.00 & 62.50 & 83.33\\
niah\_multiquery & 50.00 & 59.38 & 100.00 & 43.75 & 68.75 & 100.00 & 65.62 & 68.75 & 93.75\\
niah\_multivalue & 34.38 & 59.38 & 77.08 & 28.12 & 34.38 & 71.88 & 21.88 & 25.00 & 38.54\\
niah\_single\_1 & 100.00 & 100.00 & 100.00 & 100.00 & 100.00 & 100.00 & 75.00 & 75.00 & 100.00\\
niah\_single\_2 & 100.00 & 100.00 & 100.00 & 100.00 & 100.00 & 100.00 & 87.50 & 87.50 & 100.00\\
niah\_single\_3 & 75.00 & 62.50 & 70.83 & 75.00 & 100.00 & 100.00 & 50.00 & 50.00 & 75.00\\
qa\_1 & 75.00 & 87.50 & 75.00 & 62.50 & 75.00 & 62.50 & 37.50 & 37.50 & 62.50\\
qa\_2 & 25.00 & 25.00 & 54.17 & 25.00 & 25.00 & 37.50 & 12.50 & 12.50 & 45.83\\
vt & 85.00 & 87.50 & 89.17 & 97.50 & 97.50 & 97.50 & 40.00 & 35.00 & 65.83\\
\bottomrule
\end{tabular*}
\end{table}

\subsection{RULER NoCache reference}
\label{app:ruler-nocache}
The NoCache entries use the pretrained UltraLLaDA native SGLang decoder. The 32K and 64K references were collected on an A100; the 128K reference was collected on an A800. It uses a confidence threshold of 0.9, 128-position canvases and scheduler blocks, 32-position cache blocks, and a 256-token request cap, with EOS stopping enabled. All retained records reach the length cap with 256 output tokens. Prefix, Dual, and REPRISE use a single 256-position canvas with one token transferred per forward.

At 32K and 64K, NoCache is scored on the same 104 inputs as the primary comparison, giving 83.11 and 82.47, respectively (\tabref{tab:cache-quality}).

\leavevmode The 128K NoCache score is 71.39 on a separate set of 208 inputs, with 16 per task. This set overlaps 50 of the primary 104 inputs. NoCache serves as a native-decoding reference; the cached methods use the shared fixed-step protocol. NoCache latency is measured separately under the common phase protocol in \appref{app:phase-timing}.

\FloatBarrier
\section{Latency measurement protocols}
\label{app:phase-timing}
\subsection{Prefill and decode latency}
\begin{table}[!ht]
\centering
\footnotesize
\setlength{\tabcolsep}{3pt}
\renewcommand{\arraystretch}{1.08}
\caption{\textbf{Prefill and decode latency.} Eight representative inputs, one measurement per method and input. Cells show prefill seconds / TPOT seconds per committed token over 128 fixed decode steps. Bold marks the lowest time. Each probe fills 129 positions of a 256-position generation canvas.}
\label{tab:cache-speed}
\begin{tabular*}{\linewidth}{@{\extracolsep{\fill}}lrrrrr@{}}
\toprule
\rowcolor{TableHeader}
Dataset & Input tokens & NoCache & Prefix & Dual & REPRISE\\
\midrule
RULER & 29,434 & 4.58 / 4.542 & 4.55 / 0.189 & 4.56 / 0.170 & \best{2.97 / 0.052}\\
 & 61,088 & 14.43 / 14.514 & 14.49 / 0.523 & 14.55 / 0.487 & \best{7.48 / 0.096}\\
\midrule
LongBench V1 & 24,756 & 3.76 / 3.612 & 3.61 / 0.161 & 3.61 / 0.142 & \best{2.47 / 0.050}\\
 & 37,625 & 6.62 / 6.641 & 6.67 / 0.260 & 6.63 / 0.236 & \best{4.02 / 0.061}\\
 & 72,570 & 19.42 / 19.490 & 20.06 / 1.009 & 20.28 / 0.976 & \best{10.16 / 0.432}\\
\midrule
LongBench V2 & 24,345 & 3.56 / 3.497 & 3.48 / 0.152 & 3.48 / 0.137 & \best{2.40 / 0.048}\\
 & 48,786 & 10.02 / 10.047 & 10.06 / 0.373 & 10.02 / 0.345 & \best{5.54 / 0.077}\\
 & 99,153 & 33.61 / 33.561 & 34.34 / 1.573 & 34.34 / 1.532 & \best{15.56 / 0.596}\\
\bottomrule
\end{tabular*}
\end{table}
\leavevmode We report phase timings for eight inputs: two from RULER and three each from LongBench V1 and V2. Within each evaluated dataset--length bin, inputs are selected by proximity to 24K, 48K, or 96K tokens, with input ID breaking ties. LongBench candidates come from the 128K-cap subset, with preference given to untruncated inputs. All selected inputs are untruncated and unpadded. Each method is measured once per input.

The methods run in the fixed order NoCache, Prefix, Dual, and REPRISE on one physical A800 per input. REPRISE uses the merged Seed~1 checkpoint. Computation is BF16 and feed-forward chunks have 4,096 rows. Cached KV is BF16 when the actual input has at most 65,536 tokens and FP8 above that. NoCache retains no KV between forwards. Model loading, adapter folding, and an independent full-forward warmup are excluded. The input is on the GPU before timing.

All methods use a 256-position generation canvas and 32-position blocks. Prefill latency covers canvas allocation, the initial forward at step 0, and its first token commitment. Decode latency covers steps 1--128, each committing one token, including REPRISE's full refresh at step 128. TPOT is decode latency divided by 128. This measurement fills 129 of the 256 positions with early EOS stopping disabled. Timing includes sampling and excludes final CPU trace copies and checks. GPU synchronization occurs at phase boundaries, without per-step synchronization or progress logging. The TTFT reported for these probes is the time to the first token commitment at any generation position, which need not be the first available output-prefix token. Dataset-level mean TTFT and TPOT speedups in the Introduction are arithmetic means of the per-input Dual/REPRISE latency ratios over the completed paired probes: two for RULER and three each for LongBench V1 and V2.

\subsection{Full-request retrieval latency}
We measure full-request latency on retrieval inputs with $G=\mathrm{NFE}=256$, 32-position blocks, and 4,096-row FFN chunks. REPRISE uses Seed~1. Each speedup averages per-input latency ratios measured on the same physical GPU, using the REPRISE measurement paired with the corresponding baseline. Timing includes the synchronized request, data transfers, and sampling; it excludes model loading, adapter folding, and one full-forward warmup. \tabref{tab:cache-nocache-speed} reports NoCache comparisons, and \tabref{tab:retrieval-speed-historical} reports Prefix and Dual comparisons.

\begin{table}[h]
\centering\small
\caption{Paired NoCache request timings. Times average request seconds within each method. Speedups average the latency ratios computed separately for each matched request pair.}
\label{tab:cache-nocache-speed}
\begin{tabular}{lrrrr}
\toprule
Setting & $n$ & NoCache (s) & Paired REPRISE (s) & Speedup\\
\midrule
32K & 3 & 1,369.415 & 14.304 & 95.745$\times$\\
64K & 2 & 4,112.541 & 25.902 & 158.772$\times$\\
128K & 2 & 14,068.019 & 205.089 & 68.595$\times$\\
\bottomrule
\end{tabular}
\end{table}

\leavevmode NoCache paired means are conditioned on request durations below 45 minutes, with three inputs at 32K and two each at 64K and 128K. Each method has one timed measurement per input. These inputs are used only for latency measurement.

\begin{table}[!ht]
\centering
\small
\setlength{\tabcolsep}{5pt}
\renewcommand{\arraystretch}{1.12}
\caption{\textbf{Full-request retrieval latency.} Mean request seconds and mean paired speedups over three retrieval inputs per length, with 256 forwards and 4,096-row FFN chunks. REPRISE uses Seed~1. Each pair shares its input and physical GPU.}
\label{tab:retrieval-speed-historical}
\begin{tabular*}{\linewidth}{@{\extracolsep{\fill}}lrrrrr@{}}
\toprule
\rowcolor{TableHeader}
Input & Prefix (s) & Dual (s) & REPRISE (s) & Prefix / ours & Dual / ours\\
\midrule
32K & 52.71 & 49.84 & 14.43 & 3.65$\times$ & 3.45$\times$\\
64K & 143.38 & 138.74 & 26.00 & 5.51$\times$ & 5.34$\times$\\
128K & 609.97 & 602.58 & 204.78 & 2.98$\times$ & 2.94$\times$\\
\bottomrule
\end{tabular*}
\end{table}

\FloatBarrier
\section{Fresh sparse distillation on natural tasks}
\label{app:natural-fresh-control}
\leavevmode We evaluate the three final fresh sparse checkpoints on the same 256 LongBench inputs as REPRISE and the detached-cache controls. Input tokens, source IDs, output budgets, GPU assignments, BF16 arithmetic, sparse selection, refresh schedules, and one-token transfer are matched. The three existing checkpoints yield 768 evaluations, collected in separate batches for the quality comparison below.

We score predictions with the official task metrics and average the three seed-specific paired differences for each source. Bootstrap intervals use 10,000 resamples of the 32 sources within each task, weighting the eight tasks equally. The three contrasts use RNG seeds 2026092501--2026092503 in table order, with the detached-cache interval recomputed from the original predictions. Intervals condition on the fitted checkpoints and are unadjusted for multiple contrasts. Independent CPU reconstruction of token traces verifies predictions and source-to-GPU assignments.

\begin{table}[!ht]
\centering\small
\caption{Matched LongBench training objectives. Each seed is evaluated on all 256 inputs.}
\label{tab:natural-fresh-seeds}
\begin{tabular}{lrrr}
\toprule
Seed & Fresh sparse KD & Detached cache & REPRISE\\
\midrule
 Seed~1 & 38.5674 & 39.8052 & 40.2016\\
Seed~2 & 38.5959 & 39.5881 & 40.5626\\
Seed~3 & 41.0727 & 40.4046 & 40.1741\\
\midrule
Mean & 39.4120 & 39.9326 & 40.3128\\
\bottomrule
\end{tabular}
\end{table}

\begin{table}[!ht]
\centering\small
\caption{Paired training contrasts on the same natural-task subset, including all three training seeds.}
\label{tab:natural-fresh-contrasts}
\begin{tabular}{lrr}
\toprule
Contrast & Difference (points) & 95\% paired interval\\
\midrule
REPRISE $-$ fresh sparse & +0.9008 & [-0.3604, 2.1836]\\
REPRISE $-$ detached & +0.3801 & [-1.3408, 2.0632]\\
Fresh sparse $-$ detached & -0.5207 & [-2.1679, 1.0538]\\
\bottomrule
\end{tabular}
\end{table}

\begin{table}[!ht]
\centering\small
\caption{All eight tasks, with 32 inputs each. Entries average the three training seeds.}
\label{tab:natural-fresh-tasks}
\begin{tabular}{lrrrr}
\toprule
Task & Fresh sparse KD & Detached & REPRISE & Full $-$ fresh\\
\midrule
qasper & 14.09 & 13.41 & 14.89 & +0.80\\
multifieldqa\_en & 28.97 & 26.64 & 25.58 & -3.38\\
hotpotqa & 17.97 & 22.17 & 16.12 & -1.86\\
2wikimqa & 14.77 & 17.46 & 17.32 & +2.56\\
gov\_report & 24.45 & 25.03 & 25.05 & +0.60\\
trec & 68.75 & 70.83 & 66.67 & -2.08\\
passage\_retrieval\_en & 91.41 & 90.40 & 96.09 & +4.69\\
repobench-p & 54.90 & 53.51 & 60.78 & +5.89\\
\bottomrule
\end{tabular}
\end{table}

\FloatBarrier
\section{Complete generation with confidence-based parallel decoding}
\label{app:parallel-evaluation}
\textbf{Inputs and checkpoint.} We select two inputs per RULER 32K task and three per task for eight LongBench tasks from the 104-input pools in \tabref{tab:cache-quality}. Selection uses SHA256 ordering of source IDs with a fixed prefix, independently of scores. Eligible prompts are untruncated and contain at most 32,768 tokens. Selected RULER prompts range from 29,434 to 32,691 tokens (median 32,044.5), and LongBench prompts from 3,269 to 23,245 (median 8,890). Output caps are 256 for RULER and the official task budgets of 32, 64, 128, or 512 for LongBench. The first selected RULER input per task also receives a NoCache run, giving 13 four-method comparisons. REPRISE uses the checkpoint trained with Seed~1. All 163 requests complete.

\begin{table}[!ht]
\centering\small 
\setlength{\tabcolsep}{4pt}
\renewcommand{\arraystretch}{1.08}
\caption{\textbf{Decoding workload and complete-generation latency.} Scores average tasks equally. Forward evaluations (NFE), output tokens excluding EOS, and latency average requests. The 26-input RULER and 24-input V1 rows average the final two of three timed repetitions. The 13-input NoCache comparison retains one timing measurement per method and input.}
\label{tab:parallel-workload}
\begin{tabular*}{\linewidth}{@{\extracolsep{\fill}}llrrrr@{}}
\toprule
\rowcolor{TableHeader}
Benchmark ($n$) & Method & Score & NFE & Output & Time (s)\\
\midrule
RULER 32K (26) & Prefix & 68.91 & 58.7 & 256.0 & 44.22\\
 & Dual & 74.87 & 63.5 & 256.0 & 43.54\\
\rowcolor{RepriseTint}
 & \textsc{Reprise} & \best{83.46} & 63.5 & 256.0 & \best{8.62}\\
\midrule
LongBench V1 (24) & Prefix & 40.52 & 63.2 & 116.0 & 5.20\\
 & Dual & 40.46 & 64.2 & 116.0 & 4.67\\
\rowcolor{RepriseTint}
 & \textsc{Reprise} & \best{41.77} & 65.8 & 116.0 & \best{3.02}\\
\midrule
Matched RULER 32K (13) & NoCache & 81.03 & 55.5 & 256.0 & 291.14\\
 & Prefix & 66.92 & 62.6 & 256.0 & 44.83\\
 & Dual & 72.69 & 64.3 & 256.0 & 43.71\\
\rowcolor{RepriseTint}
 & \textsc{Reprise} & \best{82.05} & 66.5 & 256.0 & \best{8.74}\\
\bottomrule
\end{tabular*}
\end{table}

\textbf{Shared transfer and stopping.} Each forward fills all eligible positions whose prediction confidence reaches 0.9, or the highest-confidence position if none qualify. Every method uses 32-position blocks and advances after the active block is filled. Prefix and Dual refresh the full sequence at each block boundary. REPRISE refreshes prompt KV every four blocks, generation KV at other boundaries, and active-block rows between boundaries. NoCache recomputes dense states on every forward. Generation ends at the output cap or at EOS once all preceding positions are filled. Prompts shorter than 4,096 tokens use the dense fallback.

\textbf{Timing.} For Prefix, Dual, and \textsc{Reprise} on the 26-input RULER and 24-input V1 sets, an untimed exact-input warmup precedes three timed repetitions; latency averages the final two. The separate 13-input NoCache comparison uses one timing measurement per method and input. We use BF16 weights, computation, and KV in the common executor, with BSR sparse attention, SDPA dense attention, and 4,096-row FFN chunks. Paired inputs run on the same physical A800. Cached methods rotate order by input index; the 13 dense controls follow the cached runs. Each method is warmed with full and active forwards at the measured shapes. Timing covers canvas allocation, forward execution, token transfer, EOS checks, and common per-step guards. It excludes model loading, adapter folding and switching, warmup, prompt transfer, token decoding, scoring, and final trace copies.

We validate the four cache policies against the reference executor using pretrained weights at boundary and active calls, including the next prompt refresh. Independent CPU checks verify confidence decisions, KV update ranges, safe EOS stopping, token traces, official scores, checkpoint identity, and GPU pairing. Bootstrap intervals use 10,000 paired resamples within tasks (RNG seed 2026092503), conditional on the checkpoint and recorded timings. The 13-input subset has one source per task, so its scores are reported descriptively.

\begin{table}[!ht]
\centering\small
\caption{Paired uncertainty for complete-generation comparisons. Speedup is the ratio of mean request times.}
\label{tab:parallel-paired-intervals}
\begin{tabular}{llrr}
\toprule
Set & Baseline & Score gain [95\% CI] & Speedup [95\% CI]\\
\midrule
RULER 32K (26) & Prefix & +14.55 [6.28, 22.82] & 5.13 [5.06, 5.20]\\
RULER 32K (26) & Dual & +8.59 [1.86, 15.32] & 5.05 [4.98, 5.12]\\
LongBench V1 (24) & Prefix & +1.25 [-3.57, 6.85] & 1.72 [1.38, 2.17]\\
LongBench V1 (24) & Dual & +1.32 [-3.55, 6.95] & 1.55 [1.29, 1.83]\\
\bottomrule
\end{tabular}
\end{table}

\begin{table}[!ht]
\centering\small
\setlength{\tabcolsep}{3pt}
\caption{Complete RULER task scores under parallel decoding. The 26-input group has two sources per task; the matched 13-input subset has one per task.}
\label{tab:parallel-ruler-tasks}
\begin{tabular}{lrrrrrrr}
\toprule
& \multicolumn{3}{c}{RULER 32K ($n=26$)} & \multicolumn{4}{c}{Matched RULER 32K ($n=13$)}\\
\cmidrule(lr){2-4}\cmidrule(lr){5-8}
Task & Prefix & Dual & REPRISE & NoCache & Prefix & Dual & REPRISE\\
\midrule
cwe & 20.00 & 10.00 & 5.00 & 40.00 & 40.00 & 20.00 & 0.00\\
fwe & 33.33 & 33.33 & 50.00 & 33.33 & 0.00 & 0.00 & 66.67\\
niah\_multikey\_1 & 100.00 & 100.00 & 100.00 & 100.00 & 100.00 & 100.00 & 100.00\\
niah\_multikey\_2 & 100.00 & 100.00 & 100.00 & 100.00 & 100.00 & 100.00 & 100.00\\
niah\_multikey\_3 & 100.00 & 100.00 & 100.00 & 100.00 & 100.00 & 100.00 & 100.00\\
niah\_multiquery & 37.50 & 37.50 & 100.00 & 100.00 & 25.00 & 25.00 & 100.00\\
niah\_multivalue & 25.00 & 62.50 & 100.00 & 100.00 & 25.00 & 100.00 & 100.00\\
niah\_single\_1 & 100.00 & 100.00 & 100.00 & 100.00 & 100.00 & 100.00 & 100.00\\
niah\_single\_2 & 100.00 & 100.00 & 100.00 & 100.00 & 100.00 & 100.00 & 100.00\\
niah\_single\_3 & 100.00 & 100.00 & 100.00 & 100.00 & 100.00 & 100.00 & 100.00\\
qa\_1 & 100.00 & 100.00 & 100.00 & 100.00 & 100.00 & 100.00 & 100.00\\
qa\_2 & 0.00 & 50.00 & 50.00 & 0.00 & 0.00 & 0.00 & 0.00\\
vt & 80.00 & 80.00 & 80.00 & 80.00 & 80.00 & 100.00 & 100.00\\
\bottomrule
\end{tabular}
\end{table}

\begin{table}[!ht]
\centering\small
\caption{Complete LongBench V1 task scores on 24 inputs.}
\begin{tabular}{lrrr}
\toprule
Task & Prefix & Dual & REPRISE\\
\midrule
2wikimqa & 8.33 & 8.33 & 15.08\\
gov\_report & 34.59 & 32.69 & 25.93\\
hotpotqa & 14.19 & 14.19 & 15.25\\
multifieldqa\_en & 24.07 & 25.30 & 25.72\\
passage\_retrieval\_en & 100.00 & 100.00 & 100.00\\
qasper & 10.95 & 11.13 & 8.19\\
repobench-p & 65.33 & 65.33 & 77.33\\
trec & 66.67 & 66.67 & 66.67\\
\bottomrule
\end{tabular}
\end{table}

\FloatBarrier

\subsection{Paired references for the long-context comparisons}
\label{app:table2-paired}

\leavevmode Table~\ref{tab:parallel-quality-speed} groups methods by benchmark. RULER uses 26 inputs and LongBench V2 uses 104. On LongBench V1, the Prefix/Dual comparison uses 24 inputs; the Prefilling-dLLM and Focus-dLLM comparisons use 256. Paired quality differences compare methods within the same V1 subset. All efficiency comparisons use the same fixed trained \textsc{Reprise} checkpoint; the three-seed main quality results are reported separately in Table~\ref{tab:cache-quality}.

\textbf{RULER.} Prefix, Dual, and \textsc{Reprise} use the shared confidence-threshold decoder, with mean times of 44.22, 43.54, and 8.62\,s. For the Prefilling-dLLM comparison, the paired \textsc{Reprise} reference scores 83.46 at 8.48\,s, giving a 14.93$\times$ speedup over 126.65\,s. Under fixed-step decoding, official fused Focus-dLLM scores 67.50 at 52.07\,s. Its matched \textsc{Reprise} reference scores 83.46 at 13.63\,s, giving a 3.82$\times$ speedup.

\textbf{LongBench V1.} On the 24-input cache-control set, \textsc{Reprise} scores 41.77 at 3.02\,s; Prefix and Dual score 40.52 and 40.46 at 5.20 and 4.67\,s, respectively. These measurements yield the 1.55$\times$ speedup over Dual reported in the text. On the 256-input set, the displayed \textsc{Reprise} result uses parallel decoding with Prefilling-dLLM: 42.51 at 2.71\,s versus 43.55 at 45.78\,s, a 16.90$\times$ speedup. Under the fixed-step decoder matched to official fused Focus-dLLM, \textsc{Reprise} scores 42.49 at 4.00\,s versus 42.46 at 8.22\,s, a 2.06$\times$ speedup.

\textbf{LongBench V2.} All methods use the shared four-token direct-option answer protocol. At 32K, the paired \textsc{Reprise} times are 6.42\,s for Prefilling-dLLM and 6.41\,s for Focus-dLLM, both at 33.65\% accuracy. Official fused Focus-dLLM scores 34.62\% at 5.12\,s. At 64K and 128K, Dual and \textsc{Reprise} both score 35.58\%; the paired times are 12.85 versus 6.88\,s and 32.73 versus 14.38\,s. The 64K comparison uses one A800 80GB GPU per method, and 128K uses two. Hardware and model-layer placement are identical within each of these paired comparisons. All ratios are calculated from unrounded measurements.

\Needspace{6\baselineskip}
\subsection{LongBench V2 at longer input caps}
\label{app:table2-v2-length}
\leavevmode Table~\ref{tab:parallel-quality-speed} reports the 32K setting. Table~\ref{tab:v2-longcap-speed} gives the additional 64K and 128K comparisons on the same 104 questions. These accuracy and latency results use one fixed checkpoint. Table~\ref{tab:cache-quality} reports three-seed quality means. Each method--input pair receives one untimed warmup and two timed repetitions; reported latency averages the two measurements and then the requests.

\begin{table}[!ht]
\centering\small 
\caption{LongBench V2 accuracy and complete-generation latency at 64K and 128K. Both methods use the same hardware and layer placement within each input-cap setting. Speedups use unrounded mean times.}
\label{tab:v2-longcap-speed}
{
\begin{tabular}{llrrr}
\toprule
 Input cap & Method & Accuracy (\%) & Time / s & Speedup\\
\midrule
64K & Dual & 35.58 & 12.85 & 1.00$\times$\\
 & \textsc{Reprise} & 35.58 & 6.88 & 1.87$\times$\\
\midrule
128K & Dual & 35.58 & 32.73 & 1.00$\times$\\
 & \textsc{Reprise} & 35.58 & 14.38 & 2.28$\times$\\
\bottomrule
\end{tabular}}
\end{table}

\subsection{Scoring work in Prefilling-dLLM}
\label{app:prefilling-scoring-work}
We use the public UltraLLaDA inter-chunk configuration: 1,024-token chunks, top-$K=2$, self-information scoring over at most 64 query tokens, full attention, and no intra-chunk token eviction. In the LLaDA scoring path, the implementation masks each scored query token separately and evaluates these variants in batches of eight before ranking all candidate chunks. This is the public \texttt{\_llada\_leave\_one\_out\_score} path in Prefilling-dLLM, revision \texttt{7ae0c9272bce3564acc3ab69ed72d099eb5631d0}. The measured baseline uses external FlashAttention in all 32 layers.

\leavevmode We audit the saved forward-call traces for all 104 LongBench V2 requests and verify every record against the final evaluation hashes. Each request averages 30.125 candidate chunks, 240.08 scoring calls, and 4.93 cache-construction/generation calls, totaling 245.01 model calls. Scoring calls are identified by their position and batch-size sequence in the leave-one-out loop, including final batches of size one. These counts refer to batched forward invocations; scoring and generation calls use different batch sizes and sequence lengths.

\leavevmode The mean measured total is 182.96\,s for Prefilling-dLLM and 6.42\,s for its paired \textsc{Reprise} run. Each request is measured after an exact-input warmup with CUDA synchronization. Timing includes input transfer, scoring, selection, cache construction, and generation; it excludes model loading, weight merging, warmup, text decoding, and benchmark scoring. This comparison uses the public LLaDA research implementation.

\FloatBarrier
\section{Intra-block cache adaptation in LLaDA2.0-mini}
\label{app:block-diffusion}
\leavevmode 
This experiment applies cache-aware training and refresh-based replay to the evolving block of a block-causal model. Prompt prefill remains dense. Completed blocks are recomputed after their tokens are finalized and appended to the prefix cache, which remains fixed while the next block is refined. The rank-8 Q/K/V and output-projection updates are active only in block computation; prompt prefill uses the frozen backbone. At evaluation, the updates are merged for the block-computation phase.

\subsection{Training and replay}
The single-seed run uses 32,640-token training prompts, 128 examples, and 32 AdamW updates with global batch size 4, learning rate $5\times10^{-5}$, zero weight decay, and gradient clipping at norm 1. Training uses $r=4$, with frozen pretrained weights and prompt caches. The student samples a 32-position block without retaining the rollout graph. We select a non-refresh prediction before the first stop token and evaluate a frozen dense teacher on the same saved block state. The objective is full-vocabulary forward KL at temperature 1, averaged over eligible masked positions in the selected sub-block. The final update supplies the evaluated checkpoint.

Replay starts at the most recent full current-block refresh preceding the selected probe and reconstructs the saved forward passes through that probe. Partial passes recompute the active sub-block's KV for their own attention but do not overwrite the retained block cache. Consequently, the selected loss depends on the latest refresh and the fixed prefix, rather than on earlier overwritten block caches. Gradients pass through construction of the retained current-block KV; the prompt cache is detached.

\subsection{Evaluation and timing}
The 48 evaluation IDs are fixed across all configurations. RULER contains 24 inputs across 12 tasks, with prompt lengths of 29,311--32,600 tokens and a 128-token generation cap. LongBench V1 contains 24 inputs across eight tasks, with prompt lengths of 3,286--23,255 tokens and task-specific caps of 32, 64, 128, or 512 tokens. Scores average tasks equally. These inputs fit within the model's 32,768-position limit.

Every configuration uses the same BF16 SDPA implementation and the same sequential eight-position refinement schedule inside 32-position blocks. A confidence threshold of 0.95 transfers one or more masked tokens, with the highest-confidence token transferred if none exceeds the threshold. The shared stopping rule uses the model's end-of-text and role-end tokens. The fresh control recomputes the entire current block at every denoising call; the other controls refresh every two or four calls. This comparison uses a shared experimental decoder for all configurations.

Each request runs on a single A800 GPU, with exclusive process ownership checked around timing. Model loading and tokenization precede timing. For each method--input pair, one untimed complete request warms up the exact input, followed by three CUDA-synchronized repetitions. Latency includes dense prompt prefill, block refinement, and completed-block cache construction. We average repetitions within each input and then inputs within each benchmark. All repeated outputs agree. Mean prefill times for the fresh and adapted $r=4$ configurations are 1.463 and 1.455\,s on RULER, and 0.698 and 0.692\,s on V1; the measured speedups therefore arise mainly after prefill.

\subsection{Implementation checks}
On a small fixed-trajectory implementation check, replay and full-history reconstruction give identical logits and a maximum absolute gradient difference of $2.91\times10^{-11}$. Detaching the retained block cache changes the gradient, confirming that the selected loss reaches its construction. A separate real-model backward check at 32K produces finite, nonzero adapter gradients. These checks validate the implemented dependency path; the small-model gradient comparison and the full-model backward check are distinct tests.

\FloatBarrier
\section{Attention-backend comparisons with Focus-dLLM}
\label{app:focus-backends}
\leavevmode 
We evaluate the public Focus-dLLM implementation in two attention paths: PyTorch SDPA and its official fused path using sgl-kernel 0.4.1. The latter calls \texttt{flash\_attn\_with\_kvcache}; it is distinct from REPRISE's FlashInfer implementation. Table~\ref{tab:parallel-quality-speed} reports official fused Focus. This appendix also reports REPRISE with sparse key gathering followed by SDPA, retaining its selection and refresh policy, to test whether its speed advantage depends on FlashInfer.

\subsection{Matched inputs and repeated measurements}
All paths use the same fixed inputs: 26 RULER requests, 256 LongBench V1 requests, and 104 LongBench V2 questions. RULER and V1 use BF16 weights and KV, 32-position generation blocks, and one token transfer per forward through the common task-specific generation budget. V2 uses FP16 and the common four-token direct-option protocol. Focus's window size, sparse ratio, prediction factor, attention-sink fraction, and skip-layer setting remain 8, 0.5, 4, 0.01, and 6. Its pretrained weights and REPRISE's adapted checkpoint remain fixed across backend switches.

Each method--input pair runs on the same physical A800 within a comparison, with competing GPU processes monitored. A complete exact-input warmup precedes each synchronized request measurement. Three separate repetitions cover every input and method. Timing includes attention selection, cache construction, and decoding, and excludes model loading, weight switching, input transfer, warmup, text decoding, and scoring. We average request latency within each repetition and then average the three repetitions. RULER and V1 quality average tasks equally; V2 reports accuracy. Each backend generates new outputs that are independently scored, and aggregate scores agree across repetitions.

\begin{table}[!ht]
\centering\small
\caption{Repeated attention-backend comparisons. Common-SDPA and official-fused comparisons have separately paired REPRISE references. Each entry averages three repetitions on all inputs.}
\label{tab:focus-backends}
\setlength{\tabcolsep}{5pt}
\renewcommand{\arraystretch}{1.08}
{
\begin{tabular*}{\linewidth}{@{\extracolsep{\fill}}llrr@{}}
\toprule
Method & Attention path & Score & Time / s\\
\midrule
\multicolumn{4}{l}{RULER: common-SDPA control}\\
Focus-dLLM & SDPA & 75.00 & 66.69\\
\textsc{Reprise} & SDPA & 81.67 & 20.47\\
\textsc{Reprise} & FlashInfer & 83.46 & 13.62\\
\midrule
\multicolumn{4}{l}{LongBench V1: common-SDPA control}\\
Focus-dLLM & SDPA & 42.00 & 9.91\\
\textsc{Reprise} & SDPA & 42.24 & 4.69\\
\textsc{Reprise} & FlashInfer & 42.49 & 3.98\\
\midrule
\multicolumn{4}{l}{RULER: official-fused comparison}\\
Focus-dLLM & Official fused & 67.50 & 52.07\\
\textsc{Reprise} & FlashInfer & 83.46 & 13.63\\
\midrule
\multicolumn{4}{l}{LongBench V1: official-fused comparison}\\
Focus-dLLM & Official fused & 42.46 & 8.22\\
\textsc{Reprise} & FlashInfer & 42.49 & 4.00\\
\midrule
\multicolumn{4}{l}{LongBench V2: shared four-token protocol}\\
Focus-dLLM & SDPA & 34.62 & 5.42\\
Focus-dLLM & Official fused & 34.62 & 5.12\\
\textsc{Reprise} & SDPA & 33.65 & 6.41\\
\bottomrule
\end{tabular*}}
\end{table}

With both methods using SDPA, REPRISE is 3.26$\times$ faster on RULER and 2.11$\times$ faster on V1, with scores of 81.67 versus 75.00 and 42.24 versus 42.00. Against official fused Focus, the paired FlashInfer implementation achieves 3.82$\times$ and 2.06$\times$ speedups. Focus's fused path is faster than its SDPA path, and its scores are measured separately: 67.50 on RULER and 42.46 on V1. On V2, fused Focus scores 34.62\% at 5.12\,s, compared with REPRISE's 33.65\% at 6.41\,s. Thus, the RULER/V1 speed advantage persists after removing REPRISE's FlashInfer dependency and after enabling Focus's official optimized path; V2 continues to favor Focus.

\end{document}